\documentclass{article} 
\usepackage{iclr2027_conference,times}

\usepackage{amsmath,amsfonts,bm}

\def\eqref#1{equation~\ref{#1}}

\def\1{\bm{1}}

\DeclareMathAlphabet{\mathsfit}{\encodingdefault}{\sfdefault}{m}{sl}
\SetMathAlphabet{\mathsfit}{bold}{\encodingdefault}{\sfdefault}{bx}{n}

\usepackage{graphicx}
\usepackage{xcolor}
\usepackage{booktabs}
\usepackage{array}
\usepackage{wrapfig}
\usepackage{hyperref}
\usepackage{url}

\title{Reveris: Adaptive Reference Conditioning for Few-Step Visual Effect Transfer}

\author{%
  Jiayang Xu\textsuperscript{*}\quad Majun Zhang\textsuperscript{*}\quad
  Siyu Chen\quad Changhao Pan\quad Zehan Wang\textsuperscript{\textdaggerdbl}\\
  \textbf{Xiaoda Yang\quad Fan Zhuo\quad Chenyuhao Wen\quad Zhou Zhao\textsuperscript{\textdagger}}\\[2pt]
  Zhejiang University\qquad \href{mailto:jiayangxu@zju.edu.cn}{\texttt{jiayangxu@zju.edu.cn}}\\
  {\small \textsuperscript{*}\,Equal contribution\quad
          \textsuperscript{\textdagger}\,Corresponding author\quad
          \textsuperscript{\textdaggerdbl}\,Project leader}
}

\hypersetup{
  hidelinks,
  pdftitle={Reveris: Adaptive Reference Conditioning for Few-Step Visual Effect Transfer},
  pdfauthor={Jiayang Xu, Majun Zhang, Siyu Chen, Changhao Pan, Zehan Wang, Xiaoda Yang, Fan Zhuo, Chenyuhao Wen, Zhou Zhao}
}

\iclrfinalcopy
\begin{document}

\maketitle
\fancyhead{}
\vspace{-25pt}

\begin{abstract}
Advances in visual generative models have expanded digital content creation, where creators seek to reuse distinctive effects across subjects and scenes.
Reference videos provide concrete demonstrations of transformations that are difficult to specify through text alone, but also entangle the intended effect with reference-specific content.
Faithful visual effect transfer therefore requires capturing the relevant change evidence while adapting its influence to the target.
We introduce \textbf{Reveris}, a four-stage training framework spanning reference adaptation, modulation calibration, multi-source guidance, and few-step distillation.
Within a shared image-to-video backbone, we combine clean-reference temporal variation with caption-conditioned content matching and target-conditioned modulation to adapt reference evidence to new content.
We further coordinate target and reference conditions through multi-source classifier-free guidance, and distill this guided behavior through distribution matching into a four-step generator.
We also construct a curated dataset of 49,194 videos spanning 350 effect types in 13 families to support learning shared effect behavior across diverse subjects and scenes.
Experiments demonstrate strong overall transfer performance, with consistent improvements in effect fidelity, source preservation, and visual quality. Our project demo is available at \url{https://reveris123.github.io/reveris/}.
\end{abstract}
\suppressfloats[t]
\begin{figure}[t]
    \centering
    \includegraphics[width=\linewidth]{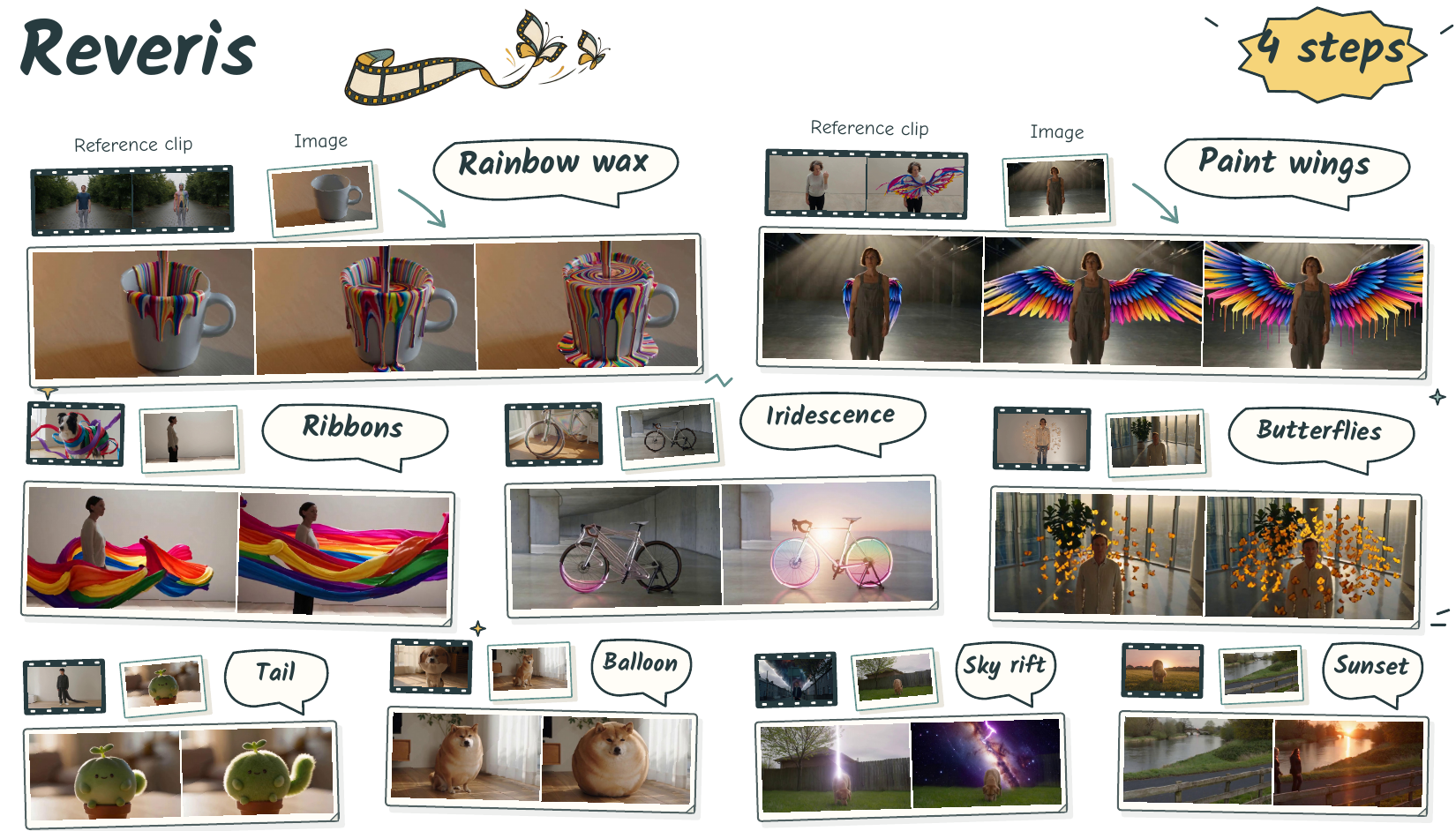}
    \caption{Reveris transfers visual effects in four denoising steps.}
    \label{fig:teaser}
\end{figure}

\section{Introduction}
\label{sec:introduction}

Rapid advances in visual generative models have expanded the possibilities of digital content creation, enabling high-quality image and video synthesis from text and visual inputs.
In digital media production, creators seek control not only over what a video depicts, but also over how its subjects and scenes transform~\citep{li2026vfxmaster}.
Making distinctive visual effects reusable across subjects and scenes allows creators to carry a desired visual concept into new compositions without being tied to the content of the original example.

Yet specifying an effect requires more than naming its category: its spatial patterns, intermediate appearances, and temporal progression can be difficult to convey precisely through text alone~\citep{li2026vfxmaster}.
A reference video provides a concrete demonstration of these properties, allowing creators to communicate the desired transformation visually rather than relying solely on a verbal description~\citep{bian2026vap}.
\emph{Visual effect transfer} uses such a demonstration and its caption, together with a user-provided source image and target prompt, to generate a video that applies the demonstrated effect to the source content.
For example, a liquid coating spreading over a person can guide the same effect on a cup (Figure~\ref{fig:teaser}).
Successful transfer must preserve the effect's characteristic behavior while adapting its realization to the new subject and scene.

Recent methods such as VAP, VFXMaster, and RefVFX have established reference-conditioned interfaces for visual effect transfer~\citep{bian2026vap,li2026vfxmaster,jones2026refvfx}.
However, a reference depicts the intended transformation together with a particular subject, background, and potentially unrelated motion.
When the target differs in shape and layout, matching the reference's appearance or reproducing its motion is insufficient: the effect's characteristic evolution must be preserved, but its spatial realization must adapt to the target.
This adaptation must allow the changes required by the effect while preserving unrelated source content.
Our comparisons illustrate the remaining difficulty: a rising fire spiral can become a vertical flame, and a surface material conversion can become a loose covering (Figure~\ref{fig:baseline_comparison}).
Such outputs retain a broad resemblance to the effect but miss its defining dynamics or its interaction with the target's structure.
The challenge is therefore not simply to inject reference features, but to determine which evidence captures the intended visual change and how its influence should depend on the target.

To this end, we introduce \textbf{Reveris}, a four-stage framework that learns adaptive reference conditioning within a shared image-to-video backbone and distills the resulting guided teacher into a four-step generator.
We first fine-tune interaction self-attention to establish reference--target conditioning (Stage~I).
Since effects unfold through changes in appearance and geometry, temporal differences in clean reference latents provide an observable cue to their evolution.
We therefore augment caption-conditioned content matching with a soft temporal-variation prior, allowing reference attention to draw on both observed change and semantic context.
The influence of this cue, however, should depend on how the effect is to be realized on the target.
Accordingly, we introduce adaptive reference modulation: learned signed amplitudes let attention heads favor or downweight stronger variation, while gates conditioned on the source image and target prompt scale this bias for each target.
We then calibrate these new modulation parameters with the adapted backbone frozen (Stage~II).

Moreover, This target-aware use of reference evidence calls for balancing target intent with the reference's semantic and visual guidance during sampling.
We therefore use multi-source classifier-free guidance (CFG)~\citep{ho2022classifierfree,zhong2025fada}, with separate scales for the incremental contributions of target text, reference text, and reference visuals.
To support this control, we jointly refine reference attention and modulation under hierarchical condition dropout (Stage~III).
However, multi-source guidance requires four conditioned predictions at every denoising step, substantially multiplying the cost of generation.
We therefore distill the combined guidance behavior into a four-step student using distribution matching distillation (DMD)~\citep{yin2024dmd,yin2024dmd2}, preserving the coordinated control of multiple conditions while eliminating repeated guidance evaluations at inference (Stage~IV).
The student retains all input conditions and adaptive modulation while requiring only one fully conditioned prediction per step.

Learning this reference-conditioned control requires examples of the same effect across different subjects and scenes.
Such cross-content supervision encourages the model to preserve shared effect behavior while adapting its realization to the target content.
We therefore construct a curated dataset of 49,194 target videos spanning 350 effect types in 13 families.
The dataset provides cross-content reference--target pairs with verified effect realizations and observation-based captions.

On 2,004 test cases, four-step Reveris achieves the highest mean effect-fidelity, source-preservation, and visual-quality scores among the compared methods under direct vision--language assessment.

Our contributions are summarized as follows:
\nopagebreak
\begin{itemize}
    \item We develop Reveris, a four-stage training framework spanning reference adaptation, modulation calibration, multi-source guidance, and few-step distillation, enabling faithful and efficient transfer of demonstrated effects to new content.
    \item We introduce adaptive reference modulation that combines clean-reference temporal variation with content-based matching, using learned signed amplitudes and target-conditioned gates to control the cue's influence.
    \item We construct a curated dataset of 49,194 target videos spanning 350 effect types, with observation-based captions, verified effect realization, and within-effect pairing to supervise transfer across subjects and scenes.
\end{itemize}
\section{Related Work}
\label{sec:related_work}

\textbf{Visual effect generation and transfer.}
VFX Creator~\citep{liu2025vfxcreator} combines LoRA adaptation with spatial and temporal controls; Omni-Effects~\citep{mao2026omnieffects} composes effects through LoRA experts and spatially aware prompts.
For reference-based transfer, VAP~\citep{bian2026vap} couples a trainable reference expert to a frozen backbone through joint attention.
VFXMaster~\citep{li2026vfxmaster} uses an in-context attention mask and supports concept-token adaptation for unseen effects.
RefVFX~\citep{jones2026refvfx} jointly conditions on reference and input latents for image-to-video and video-to-video transfer.
EffectMaker~\citep{yang2026effectmaker} adds effect reasoning, while P-Flow~\citep{zhao2026pflow} refines prompts using a vision--language model and a reference-derived noise prior.
Their datasets use specialist generators~\citep{liu2025vfxcreator,bian2026vap}, image editing followed by first--last-frame synthesis~\citep{mao2026omnieffects,yang2026effectmaker}, or mixed pipelines~\citep{jones2026refvfx}.
We adopt within-effect pairing~\citep{li2026vfxmaster,jones2026refvfx}, with observation-based captions and separate effect and quality checks.
Reveris connects target-dependent reference modulation with few-step generation, addressing reference use and inference cost together.

\textbf{Motion transfer and reference conditioning.}
LMP~\citep{chen2025lmp} selects foreground reference tokens through text--video attention and reweights their keys.
FlexiAct~\citep{zhang2025flexiact} combines an image-conditioned adapter with per-reference embeddings and timestep-dependent attention.
DeT~\citep{shi2025det} learns motion through shared temporal kernels and point-tracking supervision.
For image conditioning, OminiControl~\citep{tan2025ominicontrol} uses an attention bias to adjust conditioning strength at inference.
Reveris augments video-reference attention with a temporal-variation prior and predicts its modulation from the source image and target text.

\textbf{Few-step generation and guidance distillation.}
DMD~\citep{yin2024dmd} matches output distributions through score estimates; DMD2~\citep{yin2024dmd2} stabilizes training and extends it to few-step sampling.
CausVid~\citep{yin2025causvid} distills a bidirectional video teacher into a causal generator; Self Forcing~\citep{huang2025selfforcing} trains on autoregressive self-rollouts; rCM~\citep{zheng2026rcm} combines consistency with score regularization.
For controllable generation, FlashMotion~\citep{li2026flashmotion} adapts trajectory-control modules to a distilled backbone, while FADA~\citep{zhong2025fada} distills audio and reference guidance through learnable guidance tokens.
Reveris distills the reference-modulated teacher's target-text, reference-text, and reference-video guidance at fixed scales into four fully conditioned predictions, reducing denoising steps and CFG cost.

\section{Dataset Construction}
\label{sec:dataset}

\begin{figure}[t]
    \centering
    \includegraphics[width=\linewidth]{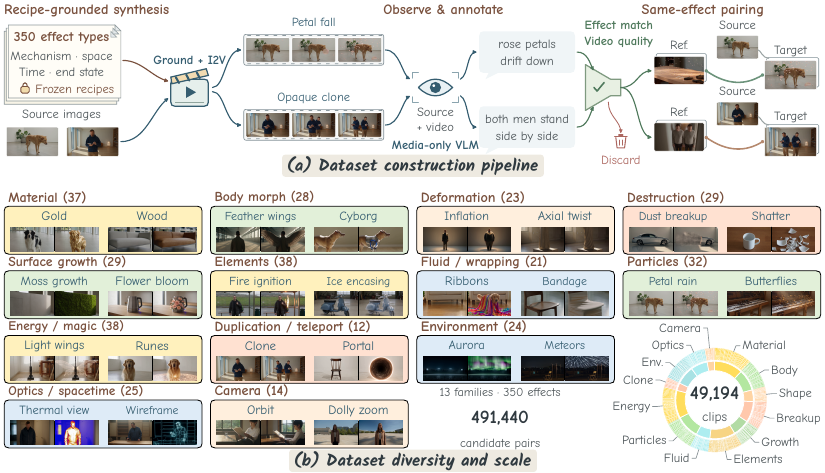}
    \caption{Dataset construction and effect diversity.}
    \label{fig:dataset}
\end{figure}

Learning reference-conditioned transfer requires examples of the same effect across different subjects and scenes.
We generate and verify multiple realizations of each effect, then pair accepted videos to create transfer training examples (Figure~\ref{fig:dataset}).

\textbf{Generating effect videos.}
We organize effects by their visual transformation, including material changes, shape deformation, particle phenomena, and environmental changes.
Each effect has a recipe specifying the affected region, required initial state, temporal progression, visible intermediate states, and final outcome.
For each recipe, we use a vision--language model (VLM) to describe concrete scenes with people, animals, objects, vehicles, or environments, varying appearance and background.
We generate a source clip and retain its first frame when the required subject or surface is clearly visible and the effect has not yet occurred.
The VLM then identifies the entities and spatial locations in this image to which the recipe applies.
We combine this information with the recipe to form an image-to-video prompt specifying the transformation, content to preserve, and continuous progression from the initial state.
We animate the source image with Seedance~2.0, Seedance~2.5, Kling, and Veo~3.1 to obtain candidate effect videos.\footnote{Model information: \href{https://seed.bytedance.com/en/seedance2_0}{Seedance 2.0}, \href{https://seed.bytedance.com/en/seedance2_5}{Seedance 2.5}, \href{https://klingai.com/}{Kling}, and \href{https://deepmind.google/models/veo/}{Veo 3.1}.}

\textbf{Captioning and filtering generated videos.}
Generation may deviate from the recipe, so we annotate what each video actually depicts.
Given the source image and generated video, the VLM records the subject, affected region, onset and progression of the change, intermediate states, final appearance, and camera motion.
These observations provide a separate training caption for each video.
We then check whether the observed transformation realizes the intended effect and assess source correspondence, shot continuity, structural integrity, and unrelated changes.
A candidate must satisfy both effect and quality checks: missing or incorrect effects, shot changes, severe artifacts, and dominant unrelated transformations cause rejection.
Minor differences in timing, color, or intensity are accepted when the defining effect remains visible and the video is usable.
Accepted videos retain their original effect labels, forming pools of captioned examples with varied visual realizations.

\textbf{Forming transfer training samples.}
For each retained target video, we sample up to ten other videos without replacement from the same effect pool and split, excluding the target itself.
During training, we sample one reference and combine it with the source image used to generate the target.
The target and reference each retain their own observed caption; these paired visual and textual conditions supervise generation of the target video.
Reference and target share an effect category while depicting different subjects or scenes, with no required framewise correspondence.
The dataset contains 49,194 target videos across 350 effect types in 13 families, yielding 491,440 candidate reference--target pairs.

\section{Method}
\label{sec:method}

Given a source image $I$, a reference video $R$, target text $p$, and a reference caption $p_r$, we generate a video $Y$ that realizes the demonstrated effect on the source content.
Let $z_0=\mathcal{E}(Y)$ and $r=\mathcal{E}(R)$ be VAE latents.
We corrupt only the target as $z_t=(1-t)z_0+t\epsilon$, with $t\in[0,1]$ and $\epsilon\sim\mathcal{N}(0,\mathbf{I})$; the reference stays clean.
The full condition is $c=(I,p,p_r,\mathcal{R})$, where $\mathcal{R}$ groups the reference video and its first-frame image conditions.
We train a teacher $v_\phi(z_t,t;c)$ to predict $\epsilon-z_0$ with flow matching~\citep{lipman2023flowmatching}, then distill it into a four-step student.

\subsection{Reference Adaptation}
\label{sec:method_overview}

\begin{figure}[t]
    \centering
    \includegraphics[width=\linewidth]{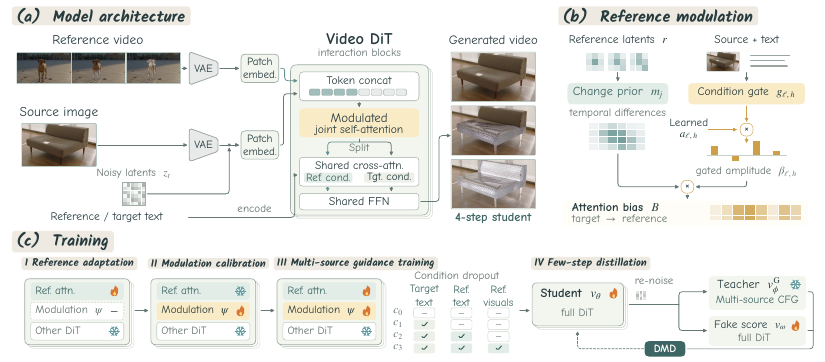}
    \caption{Reveris combines adaptive reference conditioning with guided distillation.}
    \label{fig:model}
\end{figure}

We adapt a pretrained Wan I2V backbone~\citep{wan2025wan} to process target and reference token groups (Figure~\ref{fig:model}).
In designated interaction blocks, the two groups are concatenated for joint self-attention, then each group cross-attends to its own image and text conditions through a shared cross-attention module.
Other blocks update only target tokens, while reference tokens bypass them.
In \emph{Stage~I: reference adaptation}, we fine-tune interaction self-attention to establish reference conditioning without adding parameters.
Further conditioning details appear in Appendix~\ref{app:method}.

\subsection{Adaptive Reference Conditioning}
\label{sec:adaptive_reference}

We augment content-based matching with reference temporal variation.
Evolving effects alter local appearance and geometry, motivating attention to changing reference content.
We measure this cue in the clean reference $r$, since differences in noisy target latents $z_t$ also reflect diffusion noise.

For a $C$-channel reference latent vector $r_{\tau,u}$ at time $\tau$ and spatial location $u$, define
\begin{equation}
    d_{\tau,u}=\frac{\|r_{\tau,u}-r_{\tau-1,u}\|_2}{\sqrt{C}},
    \qquad m=\mathcal{N}_{\kappa}\!\left(\operatorname{Pool}(d)\right).
    \label{eq:reference_difference}
\end{equation}
Pooling aligns differences with reference tokens; $\mathcal{N}_{\kappa}$ normalizes by their per-reference mean and clips at $\kappa$.
The resulting $m_j$ records local visual change, including motion and appearance changes.

We use $m_j$ as a soft attention bias and condition reference features on $p_r$ through cross-attention to supply semantic context for content-based matching.
To learn how each head uses this cue, we assign each interaction block $\ell$ and head $h$ a trainable scalar amplitude $a_{\ell,h}\in\mathbb{R}$, initialized to zero and shared across inputs.
To adapt its influence to the target, we pool projected source-image and target-text tokens into $\bar e$ and predict a gate:
\begin{equation}
    g_{\ell,h}(I,p)=\operatorname{sigmoid}\!\left([W_\ell\bar e+b_\ell]_h\right),
    \qquad \beta_{\ell,h}=a_{\ell,h}\,g_{\ell,h}(I,p).
    \label{eq:reference_gate}
\end{equation}
The amplitude determines the sign of the bias; the gate scales its magnitude for each input.

For joint projections $Q,K,V$, we bias attention from target queries to reference keys:
\begin{equation}
    \operatorname{Attn}(Q,K,V)=\operatorname{softmax}\!\left(\frac{QK^\top}{\sqrt{d_h}}+B\right)V,
    \quad
    B_{ij}=\begin{cases}
        \beta_{\ell,h}m_j,& i\in\mathcal{I}_{\mathrm{tar}},\ j\in\mathcal{I}_{\mathrm{ref}},\\
        0,&\text{otherwise},
    \end{cases}
    \label{eq:modulated_attention}
\end{equation}
where $d_h$ is the head dimension and $\mathcal{I}_{\mathrm{tar}},\mathcal{I}_{\mathrm{ref}}$ index target and reference tokens.
A positive $\beta_{\ell,h}$ favors reference keys with greater temporal variation; a negative value reverses this preference.
The bias combines with content-based similarities to determine attention.

In \emph{Stage~II: modulation calibration}, we freeze the adapted backbone and train only the new parameters $\psi=\{a_\ell,W_\ell,b_\ell\}_\ell$ using the same flow-matching objective.

\subsection{Multi-Source Guidance}
\label{sec:teacher_training}

Reference text and video provide semantic and visual controls alongside the target prompt, motivating CFG for each source.
We retain the source image and introduce these controls progressively: target text establishes the desired output, followed by the reference description and then its visual realization.
In \emph{Stage~III: multi-source guidance training}, we jointly update $\psi$ and the interaction self-attention layers, keeping the remaining parameters frozen.
We train these predictions with hierarchical condition dropout~\citep{geffner2025proteina}, sampling one of four nested states per batch:
\begin{equation}
    \begin{aligned}
        c_0&=(I,\emptyset,\emptyset,\emptyset),&
        c_1&=(I,p,\emptyset,\emptyset),\\
        c_2&=(I,p,p_r,\emptyset),&
        c_3&=(I,p,p_r,\mathcal{R}).
    \end{aligned}
    \label{eq:conditioning_states}
\end{equation}
Here $\emptyset$ denotes a null condition.
Writing $v_j=v_\phi(z_t,t;c_j)$, the teacher combines these predictions using multi-source guidance~\citep{zhong2025fada}:
\begin{equation}
    v_\phi^{\mathrm{G}}=v_0
    +s_{\mathrm{tar}}(v_1-v_0)
    +s_{\mathrm{txt}}(v_2-v_1)
    +s_{\mathrm{vis}}(v_3-v_2).
    \label{eq:multisource_cfg}
\end{equation}
Each difference measures a condition's contribution given the preceding conditions.
Separate scales control textual guidance and visual-reference strength.

\subsection{Few-Step Distillation of the Guided Teacher}
\label{sec:guided_distillation}

Multi-source guidance requires four conditioned teacher predictions at every denoising step.
To reduce both denoising steps and repeated guidance evaluations, we distill the guided teacher in \emph{Stage~IV}.
We freeze the Stage~III teacher and initialize a student $v_\theta$ and an auxiliary fake-score network $v_\omega$ from its weights.
Following DMD/DMD2~\citep{yin2024dmd,yin2024dmd2}, we match the student's generated distribution to the guided teacher.
The teacher uses fixed guidance scales; both trainable networks receive $c_3$.
For a clean student prediction $x=z_{t_k}-t_kv_\theta(z_{t_k},t_k;c_3)$, form $y_\sigma=(1-\sigma)x+\sigma\eta$ with fresh Gaussian noise $\eta$ and $\sigma\in(0,1)$.
The teacher and fake-score networks estimate
\begin{equation}
    d_{\mathrm{T}}=y_\sigma-\sigma v_\phi^{\mathrm{G}}(y_\sigma,\sigma),
    \qquad
    d_{\mathrm{F}}=y_\sigma-\sigma v_\omega(y_\sigma,\sigma;c_3).
    \label{eq:dmd_clean_estimates}
\end{equation}
With $D$ latent elements and $\rho=D^{-1}\|x-d_{\mathrm{T}}\|_1$, the normalized DMD surrogate is
\begin{equation}
    \mathcal{L}_{\mathrm{DMD}}(\theta)=
    \mathbb{E}\!\left[\frac{1}{2D}
    \left\|x-\operatorname{sg}[x-\Delta]\right\|_2^2\right],
    \qquad \Delta=\frac{d_{\mathrm{F}}-d_{\mathrm{T}}}{\rho}.
    \label{eq:dmd_surrogate}
\end{equation}
Here $\operatorname{sg}$ stops gradients, yielding the student gradient $\Delta/D$ with respect to $x$.
Because $d_{\mathrm{T}}$ uses the combined prediction in Eq.~(\ref{eq:multisource_cfg}), this supervision incorporates all three guidance increments.
To track the changing student distribution, we alternate student updates with flow-matching updates of $v_\omega$:
\begin{equation}
    \mathcal{L}_{\mathrm{fake}}(\omega)=
    \mathbb{E}\!\left[\frac{1}{D}
    \left\|v_\omega(y_\sigma,\sigma;c_3)-(\eta-\operatorname{sg}[x])\right\|_2^2\right].
    \label{eq:fake_score_loss}
\end{equation}
For this update, $y_\sigma$ is formed from detached student predictions with fresh noise.
We train all DiT parameters of both networks.

During training, we run earlier denoising and re-noising steps without gradients and backpropagate through a uniformly selected step $k$.
The four-step sampler retains all reference conditions and adaptive modulation, making one fully conditioned prediction per step.

\section{Evaluation Protocol}
\label{sec:evaluation}

\label{sec:evaluation_testsets}
\noindent\textbf{Test cases.}
We evaluate on 2,004 cases spanning diverse subjects and scenes, with video content unseen during training.
Each case supplies a source image, reference video, target prompt, and reference caption.
To prevent leakage, test videos are excluded from all training stages, including distillation, in both target and reference roles.
All methods share the test inputs and scoring protocol.

\label{sec:evaluation_criteria}
\noindent\textbf{Video quality and transfer fidelity.}
Successful transfer must realize the demonstrated effect on the new source while maintaining video quality.
We report five VBench metrics~\citep{huang2024vbench}: subject consistency (SC), background consistency (BC), motion smoothness (MS), aesthetic quality (AQ), and imaging quality (IQ).
These output-only measures can reward a consistent video that omits the effect, whereas a valid transformation may require appearance changes.
To assess transfer directly, GPT-5.6 Sol jointly inspects the source image, sampled reference and output frames, and task descriptions.
It assigns 0--5 scores for effect fidelity (EF), source preservation (SP), temporal consistency (TC), reference disentanglement (RD), visual quality (VQ), and locality of changes (EL), allowing effect-required changes while penalizing incidental reference copying.

\noindent\textbf{Evidence-grounded evaluation agent.}
Our agent first describes the output without access to source, reference, or task information~\citep{han2025videobench,zhang2025evaluationagent}.
It then compares this observation with the reference using motion, appearance-change, subject-similarity, and leakage evidence.
Uncertain judgments receive targeted review, including crops of suspected reference leakage.
The agent scores semantic fidelity (SF), subject--reference disentanglement (SRD), temporal coherence (TC), and reference leakage (RL) on 0--1 scales; higher RL means less leakage.

\begin{table}[t]
\centering\small
\setlength{\tabcolsep}{2.5pt}
\renewcommand{\arraystretch}{1.04}
\caption{Transfer quality on 2,004 test cases. Best and second-best displayed values are bold and underlined. Definitions are in Section~\ref{sec:evaluation_criteria}.}
\label{tab:main_comparison}
\begin{tabular*}{\linewidth}{@{\extracolsep{\fill}}lrrrrrrrr@{}}
\toprule
 &  & \multicolumn{6}{c}{GPT-5.6 Sol (0--5)} &  \\
\cmidrule(lr){3-8}
Method & Steps & EF$\uparrow$ & SP$\uparrow$ & TC$\uparrow$ & RD$\uparrow$ & VQ$\uparrow$ & EL$\uparrow$ & Avg.\ Rank$\downarrow$ \\
\midrule
VAP & 50 & 2.530 & 3.247 & 2.937 & 4.961 & 3.036 & 3.120 & 7.50 \\
VFXMaster & 50 & 3.020 & 3.499 & 3.123 & 4.951 & 2.932 & 3.581 & 5.67 \\
RefVFX & 50 & 2.735 & 3.375 & 3.100 & 4.973 & 3.034 & 3.443 & 6.33 \\
RefVFX+CausVid & 6 & 2.778 & 3.543 & 3.358 & 4.974 & 3.153 & 3.400 & 4.50 \\
\midrule
Reveris w/o prior & 50 & 2.927 & 3.550 & 3.326 & \underline{4.980} & 3.159 & 3.635 & 3.17 \\
Reveris w/o gate & 50 & 2.597 & 3.465 & 3.143 & 4.971 & 3.101 & 3.574 & 5.67 \\
Reveris Teacher & 50 & \underline{3.073} & \underline{3.628} & \underline{3.407} & 4.977 & \underline{3.249} & \underline{3.734} & \underline{2.17} \\
Reveris (Ours) & 4 & \textbf{3.110} & \textbf{3.700} & \textbf{3.468} & \textbf{4.982} & \textbf{3.392} & \textbf{3.892} & \textbf{1.00} \\
\bottomrule
\end{tabular*}
\par\vspace{5pt}
\begin{tabular*}{\linewidth}{@{\extracolsep{\fill}}lrrrrrrrrr@{}}
\toprule
 & \multicolumn{4}{c}{Agent (0--1)} & \multicolumn{5}{c}{VBench (0--1)} \\
\cmidrule(lr){2-5}\cmidrule(lr){6-10}
Method & SF$\uparrow$ & SRD$\uparrow$ & TC$\uparrow$ & RL$\uparrow$ & SC$\uparrow$ & BC$\uparrow$ & MS$\uparrow$ & AQ$\uparrow$ & IQ$\uparrow$ \\
\midrule
VAP & 0.685 & 0.916 & 0.794 & 0.932 & 0.821 & 0.888 & 0.983 & 0.547 & 0.596 \\
VFXMaster & 0.808 & 0.937 & 0.859 & 0.930 & \underline{0.861} & 0.901 & \textbf{0.989} & 0.538 & 0.612 \\
RefVFX & 0.745 & 0.930 & 0.845 & 0.929 & 0.845 & 0.898 & \underline{0.988} & 0.556 & \underline{0.639} \\
RefVFX+CausVid & 0.753 & 0.942 & \underline{0.868} & 0.931 & \textbf{0.868} & \underline{0.906} & 0.986 & \textbf{0.582} & \textbf{0.693} \\
\midrule
Reveris w/o prior & 0.798 & 0.942 & 0.849 & \underline{0.934} & 0.836 & 0.897 & 0.985 & 0.562 & 0.629 \\
Reveris w/o gate & 0.704 & 0.935 & 0.860 & \underline{0.934} & 0.848 & 0.901 & 0.987 & \underline{0.566} & 0.632 \\
Reveris Teacher & \underline{0.811} & \underline{0.947} & 0.863 & \textbf{0.936} & 0.850 & 0.904 & 0.987 & 0.559 & 0.627 \\
Reveris (Ours) & \textbf{0.822} & \textbf{0.951} & \textbf{0.882} & \textbf{0.936} & 0.858 & \textbf{0.908} & \underline{0.988} & \underline{0.566} & 0.637 \\
\bottomrule
\end{tabular*}
\end{table}

\noindent\textbf{Aggregation and inference cost.}
Each evaluator uses fixed prompts and inference settings across methods (Appendix~\ref{app:evaluation}).
We average judge scores equally over cases and use VBench's official aggregation.
Avg.\ Rank averages ranks across the six direct-VLM dimensions; lower is better~\citep{han2025videobench}.
Latency covers condition encoding, denoising, and decoding; denoiser evaluations (NFE) count every CFG branch.

\section{Experiments}
\label{sec:experiments}

\subsection{Experimental Setup}
\label{sec:experimental_setup}

Reveris builds on Wan2.1-I2V-14B-480P~\citep{wan2025wan} and denotes the four-step student unless specified otherwise.
\emph{Reveris Teacher} is the 50-step Stage~III model with guidance scales $(4,5,2)$.
We compare with VAP~\citep{bian2026vap}, VFXMaster~\citep{li2026vfxmaster}, RefVFX~\citep{jones2026refvfx}, and six-step RefVFX+CausVid~\citep{yin2025causvid}.
All methods use the same source images, reference videos, and target prompts; reference captions are supplied where supported by their native interfaces.
Each output contains 49 frames at $832\times480$ and 16\,fps.
Scoring follows Section~\ref{sec:evaluation}; RefVFX uses a public reimplementation.
The appendix provides training and sampling configurations and supplementary analyses.

\begin{figure}[t]
    \centering
    \includegraphics[width=\linewidth]{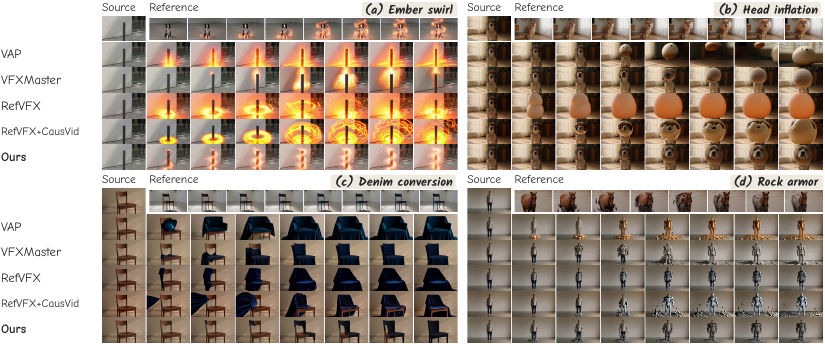}
    \caption{Qualitative comparison at matched output frames.}
    \label{fig:baseline_comparison}
\end{figure}

\subsection{Quantitative Comparison}
\label{sec:main_comparison}
\label{sec:quantitative_comparison}

\textbf{Transfer performance.}
Reveris ranks first across all six direct-VLM dimensions in Table~\ref{tab:main_comparison}.
Relative to the strongest external baseline on each axis, it improves EF by 0.090, SP by 0.156, and VQ by 0.239.
These joint gains indicate that the demonstrated transformation is reproduced while the source subject and scene are preserved.
The highest agent SF, SRD, and TC scores provide complementary support for faithful transfer with coherent motion and limited reference-content leakage.

RefVFX+CausVid leads VBench SC, AQ, and IQ but trails on EF, illustrating the distinction between output quality and reference fidelity.
Additional evaluation on 500 EffectData cases~\citep{yang2026effectmaker} and with alternative VLMs supports the transfer-quality trends.

\begingroup
\setlength{\intextsep}{0pt}
\setlength{\columnsep}{12pt}
\begin{wraptable}{l}{0.52\textwidth}
\centering\small
\setlength{\tabcolsep}{3pt}
\setlength{\abovecaptionskip}{0pt}
\setlength{\belowcaptionskip}{3pt}
\caption{Full-video cost on one A100 80GB with CPU offloading (ten cases, three repeats). Latency includes condition encoding and decoding; NFE counts all CFG branches.}
\label{tab:efficiency}
\begin{tabular*}{\linewidth}{@{\extracolsep{\fill}}lrrr@{}}
\toprule
Method & Steps & NFE & Latency (s)$\downarrow$ \\
\midrule
VAP & 50 & 100 & 946.60 \\
VFXMaster & 50 & 100 & 812.39 \\
RefVFX & 50 & 150 & 1651.47 \\
RefVFX+CausVid & \underline{6} & \underline{18} & \underline{242.49} \\
Reveris Teacher & 50 & 200 & 1636.34 \\
\textbf{Reveris (Ours)} & \textbf{4} & \textbf{4} & \textbf{71.72} \\
\bottomrule
\end{tabular*}
\end{wraptable}

\textbf{Quality and efficiency after distillation.}
\label{sec:distillation_results}
The student retains similar EF to the teacher (3.110 vs.\ 3.073) and improves SP and VQ by 0.072 and 0.143, respectively.
Distillation reduces both sampling and guidance costs: the teacher evaluates four conditioning states at each of 50 steps, whereas the student requires four predictions in total.
Full-video generation takes 71.72\,s (Table~\ref{tab:efficiency}), giving $22.8\times$ acceleration over the teacher and $3.38\times$ over six-step RefVFX+CausVid.
The resulting model retains the guided teacher's transfer quality while achieving the lowest measured generation cost among the compared methods.
\par\endgroup

\begin{figure}[t]
    \centering
    \includegraphics[width=\linewidth]{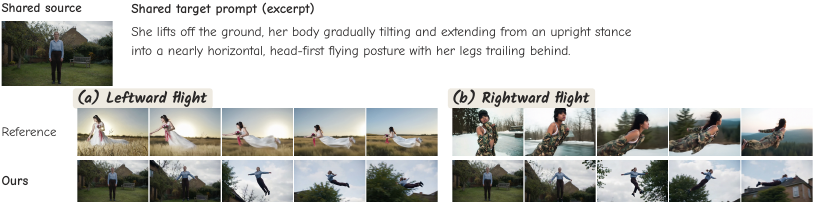}
    \caption{Reference video and caption vary jointly; source image, target text, and seed are fixed.}
    \label{fig:reference_control}
\end{figure}

\subsection{Qualitative Comparison}
\label{sec:qualitative_comparison}

\textbf{Effect structure and target fit.}
In Figure~\ref{fig:baseline_comparison}, VAP turns ember swirl into a vertical flame and RefVFX+CausVid produces horizontal rings, while Reveris follows the reference's rising spiral.
For denim conversion, Reveris fits the material to the chair's surface, whereas several baselines drape cloth over it.
The head-inflation example further illustrates identity preservation during deformation.

\textbf{Paired reference control.}
In Figure~\ref{fig:reference_control}, we fix the source image, target prompt, and seed, and change the reference video together with its matched caption.
Although the target prompt leaves flight direction open, four-step Reveris follows the opposite reference directions while retaining the source subject and scene.
This example shows that the paired reference steers a property unspecified by the target text, and that this responsiveness survives distillation.

\subsection{Ablation Studies}
\label{sec:ablation_studies}
\label{sec:reference_ablation}

\textbf{Adaptive reference modulation.}
We compare three separately trained designs: reference interaction alone (\emph{w/o prior}), a temporal-variation bias with learned, target-independent amplitudes (\emph{w/o gate}), and the adaptive teacher.
Table~\ref{tab:main_comparison} shows that adaptive modulation improves EF and SP over interaction alone by 0.146 and 0.078.
The ungated variant falls below interaction alone on EF (2.597 vs.\ 2.927).
These comparisons favor target-dependent modulation of the cue.

\begin{figure}[t]
    \centering
    \includegraphics[width=\linewidth]{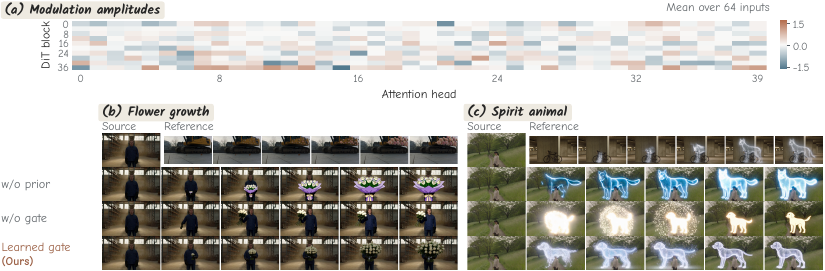}
    \caption{Reference modulation: mean effective amplitudes $\beta_{\ell,h}$ and qualitative ablations.}
    \label{fig:reference_ablation}
\end{figure}

In Figure~\ref{fig:reference_ablation}, adaptive modulation spreads flowers across the subject and preserves the translucent animal's outline; the alternatives limit flower growth or miss translucency.
The mean effective amplitudes contain both positive and negative values, reflecting different preferences for reference variation across heads.
With teacher weights, inputs, and noise fixed, replacing the change map by its mean or shuffling its positions alters object shape and effect progression in the diagnostic examples, showing sensitivity to cue placement.

\textbf{Multi-source guidance.}
Across five settings of the fixed teacher, $(1,1,1)$ retains all inputs without CFG extrapolation but gives the weakest effect fidelity.
Increasing only visual guidance from $(5,5,2)$ to $(5,5,5)$ raises EF while reducing SP, TC, and VQ.
Our default $(4,5,2)$ yields the highest mean direct-VLM TC and VQ, with aggregate performance close to $(4,4,2)$.
Qualitative comparisons further favor the default's control over the affected region and completion of the transformation.
Together, these results support balancing the three guidance sources before distillation.

\section{Conclusion}
\label{sec:conclusion}

We presented Reveris, a four-stage framework for adaptive reference conditioning and few-step visual effect transfer.
Clean-reference temporal variation and target-conditioned attention modulation adapt demonstrated effects to new content.
Multi-source guidance coordinates target and paired reference conditions; distribution matching distillation transfers this guidance to a four-step student.
Supported by our curated transfer dataset, Reveris achieves strong effect fidelity and visual quality on 2,004 test cases, with $22.8\times$ faster generation than its 50-step teacher.

\clearpage
\subsection*{AI use statement}
In this work, we used generative AI tools for constructing and annotating synthetic datasets, refining research ideas and experimental designs, qualitative analysis and interpretation of results, and translation.
Generative video models produced candidate training videos, while vision--language models supported scene descriptions, video captioning, filtering, and automated evaluation.
Tasks involving formal mathematical proofs are not applicable to this empirical study.
Additionally, we used generative AI tools for literature retrieval, manuscript drafting and editing, figure preparation, and development of supporting data-processing, evaluation, and visualization code.
We have reviewed all AI-assisted work.
Specifically, we checked technical descriptions and reported results against the implementation and experimental records, and verified cited references against their sources.
We take responsibility for the final content of this work, including text, claims, data, code, and other artifacts produced with the aid of generative AI.

\subsection*{Ethics statement}
Reveris is intended to support creative visual effect production.
Like other video generation methods, it could be misused to create misleading depictions or unauthorized transformations of identifiable people.
Responsible use should respect privacy, obtain appropriate permission for source and reference media, and clearly identify synthetic outputs when they could be mistaken for authentic recordings.
Our training corpus is synthetically generated, and evaluation relies on automated metrics and vision--language models.
These data and evaluators may reflect biases inherited from their underlying models, which should be considered when interpreting results and deploying the method.
Use and distribution of related resources should respect applicable licenses and usage terms.

\clearpage
\bibliography{iclr2027_conference}
\bibliographystyle{iclr2027_conference}

\clearpage
\appendix
\numberwithin{equation}{section}
\section{Additional Method Details}
\label{app:method}

This appendix specifies the reference-conditioning operations, teacher training, and guided distillation used in Section~\ref{sec:method}.

\subsection{Reference Conditioning}
\label{app:reference_conditioning}

\paragraph{Token groups and positional encoding.}
Both token groups use the pretrained I2V conditioning interface: video latents are accompanied by first-frame latent conditions and image embeddings, together with the corresponding text.
The target receives the source image and target text; the reference receives its own first frame and caption.
The reference tokens use a zero noise timestep.
Following VAP~\citep{bian2026vap}, its temporal token coordinates occupy $-T'_r,\ldots,-1$, preceding target coordinates $0,\ldots,T'_y-1$, where $T'_r$ and $T'_y$ are token-grid lengths.
Spatial coordinates are unchanged.
Joint self-attention concatenates the two token groups along the sequence dimension and retains the backbone's query/key normalization and rotary position encoding.
For cross-attention and feed-forward updates, the two groups are stacked along the batch dimension and processed by the same modules, with each batch entry retaining its own conditions.
Our DiT has 40 blocks with 40 heads, with reference interactions enabled at zero-based block indices $\{0,4,\ldots,36\}$.

\paragraph{Variation prior.}
For $r\in\mathbb{R}^{C\times T_r\times H_r\times W_r}$, Eq.~(\ref{eq:reference_difference}) is evaluated at $\tau=2,\ldots,T_r$.
We copy the first available difference to $d_{1,u}$; a single-frame reference has zero variation.
Average pooling uses the DiT patch size and stride, producing $\widetilde d_j$ for each reference token; our model uses $C=16$ and a $(1,2,2)$ temporal--spatial patch size.
The normalization operator in the main text is
\begin{equation}
    m_j=\begin{cases}
        \min\!\left(\kappa,\widetilde d_j/\bar d\right),&\bar d>\varepsilon_0,\\
        0,&\bar d\leq\varepsilon_0,
    \end{cases}
    \qquad
    \bar d=\frac{1}{N_r}\sum_{j=1}^{N_r}\widetilde d_j,
    \label{eq:reference_prior}
\end{equation}
where $N_r$ is the number of reference tokens, $\varepsilon_0=10^{-6}$, and $\kappa=3$.
The threshold handles references with negligible latent variation, while clipping limits extreme differences.
The prior is computed from the clean video latent channels before patch embedding; auxiliary first-frame conditioning channels do not enter this calculation.
Differences computed from noisy target latents would also reflect differences in the sampled noise, which can dominate at high noise levels.
Using the clean reference provides an observed temporal cue throughout denoising.

\paragraph{Attention bias and conditioning.}
The trainable scalar $a_{\ell,h}$ sets the sign and baseline magnitude of the bias and is shared across inputs; the target-conditioned gate scales its magnitude for each input.
All target queries in one head share this reference-key bias.
The gate receives pooled source-image and target-text tokens, while reference variation enters through $m$.
For fixed conditions, gates remain constant across denoising steps.
Reference text supplies semantic context through cross-attention to the reference token group.
These caption-conditioned features participate in subsequent interaction blocks and provide semantic context for content-based matching.
This feature-conditioning path leaves the calculation of $m$ unchanged.

\subsection{Teacher Training and Conditioning States}
\label{app:teacher_training}

\paragraph{Supervised objective.}
Stages~I--III minimize
\begin{equation}
    \mathcal{L}_{\mathrm{FM}}(\phi)=
    \mathbb{E}_{z_0,\epsilon,t,c}\!\left[
    \frac{1}{D}\left\|v_\phi(z_t,t;c)-(\epsilon-z_0)\right\|_2^2\right],
    \label{eq:teacher_flow_matching}
\end{equation}
where $D$ is the number of target latent elements and $z_t=(1-t)z_0+t\epsilon$.
Stages~I and II use the full condition.
Stage~III uses the same objective with a sampled state from Eq.~(\ref{eq:conditioning_states}).
The training variable $t$ denotes the noise proportion; the network receives the corresponding timestep scaled by 1,000.
Stage~I reuses the pretrained modules for both token groups and introduces no new parameters; only the designated self-attention weights are updated.
Stage~II introduces the amplitudes and gate projections, initializing their parameters to zero so that the added attention bias starts at zero and the gates start at $0.5$.
With ten interaction blocks, 40 heads per block, and a hidden dimension of 5,120, the amplitudes and linear gate projections introduce $10\times(40+5{,}120\times40+40)=2{,}048{,}800$ parameters in total.
The teacher and student share this architecture.

\paragraph{Hierarchical condition dropout.}
Three independently droppable condition groups admit $2^3=8$ subsets.
Our guidance rule instead uses an ordered path through these subsets: target text specifies the desired output, reference text adds the demonstration's description, and reference visuals supply its concrete realization.
We train the four prefixes of $(p,p_r,\mathcal{R})$ needed along this path, with the source image always present.
The three dropout cases remove reference visuals alone, reference text together with visuals, or all three groups.
Together with the full-condition case, these yield the four states in Eq.~(\ref{eq:conditioning_states}).
Whenever an earlier group is dropped, all subsequent groups are dropped with it.
Let $q_{\mathrm{tar}},q_{\mathrm{txt}},q_{\mathrm{vis}}$ be the hierarchical dropout probabilities.
The probabilities of the four states are
\begin{equation}
    \begin{aligned}
        \pi_0&=q_{\mathrm{tar}},&
        \pi_1&=(1-q_{\mathrm{tar}})q_{\mathrm{txt}},\\
        \pi_2&=(1-q_{\mathrm{tar}})(1-q_{\mathrm{txt}})q_{\mathrm{vis}},&
        \pi_3&=(1-q_{\mathrm{tar}})(1-q_{\mathrm{txt}})(1-q_{\mathrm{vis}}).
    \end{aligned}
    \label{eq:state_probabilities}
\end{equation}
Our Stage~III configuration uses $(q_{\mathrm{tar}},q_{\mathrm{txt}},q_{\mathrm{vis}})=(0.1,0.167,0.267)$, giving $(\pi_0,\pi_1,\pi_2,\pi_3)\approx(0.10,0.15,0.20,0.55)$.
One state is sampled for each training batch.
This nested sampling exposes the model to the four predictions required by the guidance rule.

An absent text condition is obtained by encoding an empty string.
For the reference visual group, zero-pixel inputs are passed through the VAE and image encoder to obtain null video, first-frame, and image-embedding conditions.
The source image's latent conditions and image embedding are retained in every state.
Thus $c_0$ still anchors generation to the source image.

\paragraph{Guidance interpretation.}
When $s_{\mathrm{tar}}=s_{\mathrm{txt}}=s_{\mathrm{vis}}=s$, Eq.~(\ref{eq:multisource_cfg}) telescopes to $v_0+s(v_3-v_0)$, recovering joint CFG between the same endpoint states.
Distinct scales allow each incremental contribution to receive a different weight.
Each difference compares two predictions that share all preceding conditions and differ by one added group.
The increments depend on the specified conditioning order and can contain overlapping semantic information.
The four states can be evaluated in batches; their count alone does not determine wall-clock latency.

\subsection{Distillation Objectives and Sampling}
\label{app:distillation}

\paragraph{Score relation and student update.}
For $y_\sigma=(1-\sigma)x+\sigma\eta$ with $0<\sigma<1$, a clean estimate $d$ corresponds to the score estimate
\begin{equation}
    \widehat s(d)=\frac{(1-\sigma)d-y_\sigma}{\sigma^2},
    \qquad
    \widehat s(d_{\mathrm{F}})-\widehat s(d_{\mathrm{T}})
    =\frac{1-\sigma}{\sigma^2}(d_{\mathrm{F}}-d_{\mathrm{T}}).
    \label{eq:flow_score_relation}
\end{equation}
DMD estimates a reverse-KL distribution-matching gradient from this difference~\citep{yin2024dmd,yin2024dmd2}.
The normalized surrogate in Eq.~(\ref{eq:dmd_surrogate}) expresses this update through clean predictions.
Its per-sample normalizer $\rho=D^{-1}\|x-d_{\mathrm{T}}\|_1$ averages the absolute difference over all target latent elements.
For each sample, the gradient with respect to $x$ is $\Delta/D$.
Only the generated prediction carries gradients to the student; the constructed target, including both score estimates and the normalizer, is detached.
Normalization is evaluated in FP32, with \texttt{nan\_to\_num} applied to degenerate quotients.

\paragraph{Auxiliary score learning.}
The fake-score network minimizes Eq.~(\ref{eq:fake_score_loss}) on detached student predictions, using fresh noise levels and perturbations to construct $y_\sigma$.
The teacher remains frozen, while all DiT parameters of the student and auxiliary network are updated.
We use these distribution-matching and fake-score objectives without an adversarial term.

\paragraph{Multi-step simulation and inference.}
Following DMD2~\citep{yin2024dmd2}, we simulate the student's sampling process to construct its training inputs.
For $1=t_1>\cdots>t_K>t_{K+1}=0$, start from $z_{t_1}\sim\mathcal{N}(0,\mathbf{I})$ and alternate
\begin{equation}
    \widehat z_0^{(k)}=z_{t_k}-t_kv_\theta(z_{t_k},t_k;c_3),
    \qquad
    z_{t_{k+1}}=(1-t_{k+1})\widehat z_0^{(k)}+t_{k+1}\epsilon_k,
    \label{eq:student_sampling}
\end{equation}
where the $\epsilon_k$ are independent Gaussian draws.
Training uniformly selects $k\in\{1,\ldots,K\}$, simulates earlier steps without gradients, and uses $x=\widehat z_0^{(k)}$ for the distribution-matching update.
Inference executes all $K=4$ steps and decodes the final clean prediction with the VAE.

Our student uses noise levels $(t_1,\ldots,t_5)\approx(1,0.904762,0.75,0.513158,0)$.
The teacher guidance configuration is $(s_{\mathrm{tar}},s_{\mathrm{txt}},s_{\mathrm{vis}})=(4,5,2)$; the student and fake-score network use full conditioning.
The auxiliary network receives five updates per student update, with fresh generated samples.
For the student update, score-evaluation noise levels are sampled from the central 96\% of the 1,000-level training schedule with shift 3; auxiliary updates use the full schedule.
The deployed student uses the fixed guidance behavior learned during distillation.

\section{Evaluation Details}
\label{app:evaluation}

\subsection{Test Cases and Scoring Dimensions}
\label{app:evaluation_testsets}

\paragraph{Fixed test inputs.}
The fixed test set contains 2,004 cases and 1,439 distinct reference videos, covering diverse subjects and scenes.
For each case, a target video supplies the source image through its first frame, and a distinct video with the same effect label supplies the reference.
The evaluation uses the source frame, reference video, and captions; the remaining frames of the target video are not provided to the judges.
All methods receive the same source images, reference videos, and captions through their respective conditioning interfaces.

\paragraph{Training--test separation.}
For every evaluation case, both the target video supplying its source image and the reference video are excluded from all four stages of Reveris training.
They serve neither as supervised training targets nor as reference conditions in Stages~I--III, and are also excluded from the conditioning examples used for DMD in Stage~IV.
This separation ensures that evaluation measures transfer to unseen video content.

\paragraph{What each dimension measures.}
Table~\ref{tab:evaluation_dimensions} defines the two judge rubrics.
Preservation is assessed relative to the intended effect: a transformation may legitimately change a subject's shape, material, or category.
For such cases, the rubric checks the initial source identity and whether subsequent changes follow the effect, while treating unrelated subject or scene copying as leakage.
Dimensions retain separate scores, so strong preservation or visual quality cannot conceal failure to realize the effect.

\begin{table}[t]
    \centering
    \caption{Judge dimensions. Higher scores are better in both rubrics, including the inverted reference-leakage score (RL). The two temporal dimensions share an abbreviation but use different prompts and scales.}
    \label{tab:evaluation_dimensions}
    \small
    \renewcommand{\arraystretch}{1.13}
    \begin{tabular}{@{}>{\raggedright\arraybackslash}p{0.32\linewidth}>{\raggedright\arraybackslash}p{0.64\linewidth}@{}}
        \toprule
        Dimension & Evaluation focus \\
        \midrule
        \multicolumn{2}{@{}l}{\textit{Direct VLM: separately assigned integer scores, 0--5}} \\
        Effect Fidelity (EF) & Correct effect, affected subject, strength, essential stages, temporal order, and final state. \\
        Source Preservation (SP) & Source identity and non-target content, allowing effect-required changes. \\
        Temporal Consistency (TC) & Smooth progression and completion; flicker, popping, tearing, or discontinuities. \\
        Reference Disentanglement (RD) & Transfer of the effect without copying incidental reference appearance or scene content. \\
        Visual Quality (VQ) & Clarity, geometry, structural integrity, boundaries, lighting, and physical plausibility. \\
        Edit Locality (EL) & Changes confined to the intended content, with unrelated regions remaining stable. \\
        \midrule
        \multicolumn{2}{@{}l}{\textit{Evaluation agent: continuous scores, 0--1}} \\
        Semantic Fidelity (SF) & Presence, strength, spatial coverage, and completion of the demonstrated effect. \\
        Subject--Reference Disentanglement (SRD) & Source-grounded subject identity through the transformation, avoiding reference-subject cloning. \\
        Temporal Coherence (TC) & Effect onset and progression, temporal artifacts, and subject continuity. \\
        Reference Leakage (RL) & Absence of unintended reference-specific objects, textures, colors, or shapes. \\
        \bottomrule
    \end{tabular}
\end{table}

\subsection{Direct VLM Assessment}
\label{app:evaluation_judges}

\paragraph{Primary evaluator and inputs.}
The main direct-VLM results use GPT-5.6 Sol.
The evaluator receives the source image, sampled reference and generated frames, and task descriptions, with each visual input labeled by its role.
Both videos are sampled at 2\,fps with the last frame included; timestamps and durations preserve their temporal context.
Frames are supplied at native resolution as quality-95 JPEGs with high image detail.
We use high reasoning effort, an 8,192-token response limit, and default temperature.
Prompts, input preparation, and inference settings are fixed across generation methods.

\paragraph{Scoring rubric.}
The prompt first asks the VLM to identify the transferable effect, incidental reference content, source invariants, and observed output progression, then score all six dimensions with visible evidence.
The shared anchors are 5 for success with at most minor defects, 4 for overall success with non-critical defects, 3 for partial success with clear deficiencies, 2 for weak realization, 1 for severe failure, and 0 for an absent, opposite, copied, or unusable result.
EF is capped at 1 when the effect is absent, fundamentally incorrect, or applied to the wrong subject.

\paragraph{Alternative evaluators.}
We also score the same generated outputs with Gemini 3 Flash Preview and Seed 2.0 Lite (version 260428).
Gemini uses the same frame inputs, prompt, and response limit as GPT-5.6 Sol, with maximum reasoning effort and default temperature.
Seed uses the same six-axis rubric with native video input at 2\,fps and temperature 0.
The comparison therefore measures robustness across evaluator configurations, including their input formats and inference settings.

\begin{figure}[t]
    \centering
    \includegraphics[width=\linewidth]{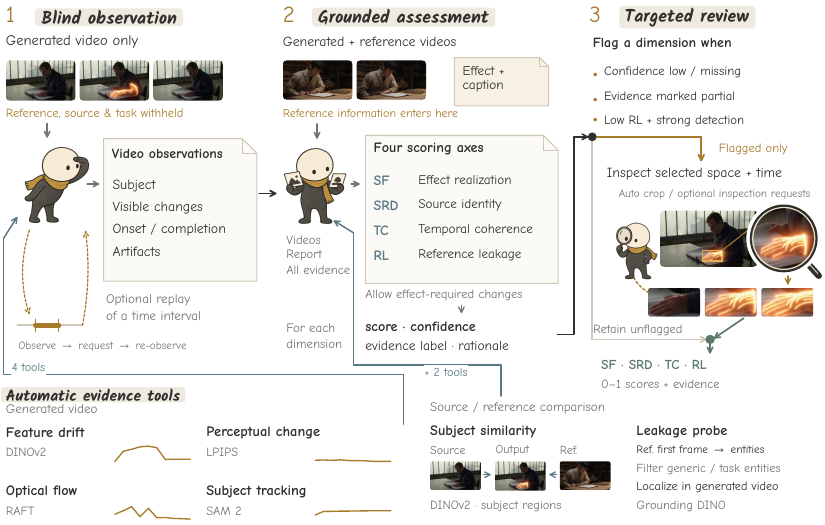}
    \caption{Evidence-grounded evaluation agent. The same VLM first observes the generated video with task and reference information withheld, then assesses transfer using the reference and tool evidence, and revisits flagged dimensions through localized inspection. Unflagged assessments remain unchanged. The lower branch separates output-only tools from source/reference comparison tools; source-image evidence enters through subject similarity. Higher RL indicates less leakage.}
    \label{fig:evaluation_agent}
\end{figure}

\begin{samepage}
\subsection{Evidence-Grounded Evaluation Agent}
\label{app:evaluation_agent}

Evaluating visual effect transfer requires judging both the intended transformation and its grounding in the source content.
A nearly static output may preserve the source yet fail to realize the effect; a successful material or category transformation may substantially change its appearance.
Our agent makes the evidence behind these judgments explicit through three stages: \emph{blind observation}, \emph{grounded assessment}, and \emph{targeted review} (Figure~\ref{fig:evaluation_agent}).
This organization follows recent work on staged video evaluation and tool-assisted assessment~\citep{han2025videobench,zhang2025evaluationagent}.
Seed 2.0 Lite carries out all three stages, with six automatic evidence tools and optional visual inspection actions.\par
\end{samepage}

\subsubsection{Blind Observation: Establishing What Happened}

The first stage receives the generated video $Y$ and four output-only tool reports: feature drift, perceptual change, optical flow, and subject tracking.
The source image $I$, reference video $R$, target caption $p$, and effect metadata are withheld.
The judge describes the initial subject, visible changes, estimated onset, completion, and observable anomalies.
If a particular interval is unclear, the judge can request a temporal replay and update its observation.

These observations anchor the subsequent assessment in what the output actually depicts.
For example, an observation of an unchanged subject remains evidence against effect realization even when the target caption describes a dramatic transformation.
The first stage assigns no quality scores; task-dependent interpretation begins in the assessment stage.

\subsubsection{Grounded Assessment: Relating Changes to the Task}

The second stage receives $Y$, $R$, the effect metadata (name, description, and onset clause when available), the target caption, the initial observations, and all six tool reports.
Two additional tools supply evidence about content origin.
\emph{Subject similarity} compares generated subject regions with the source subject and the reference's initial subject, using normalized DINOv2 features.
It reports both cosine-similarity curves and their source-minus-reference difference.
Source-image evidence reaches the VLM through this tool.
\emph{The leakage probe} searches the output for reference-specific entities, returning their detection scores, sampled-frame locations, and bounding boxes.
Together, these tools help distinguish retaining the source subject from introducing incidental reference content: the correct source subject can still carry an unwanted reference object or texture.

The rubric interprets these cues relative to the effect.
For a category-changing transformation, it checks source identity at the start and the intended transition thereafter; declining appearance similarity alone does not establish reference-subject copying.
SF concerns effect presence, strength, coverage, and completion; SRD concerns source-grounded subject identity; TC concerns progression and temporal stability; RL concerns incidental reference contamination.
For each dimension, the judge provides a score, confidence estimate, evidence label, and rationale.
Scores lie in $[0,1]$, with 1, 0.5, and 0 anchoring successful, partial, and failed realization of the criterion.
The evidence label is one of \texttt{support}, \texttt{partial}, \texttt{contradict}, or \texttt{missing}; each rationale refers to an observation or tool measurement.
Confidence is the judge's self-reported certainty and is used to route review, without weighting the reported scores.

\begin{table}[t]
    \centering
    \caption{Automatic evidence tools. The first four inspect only the generated video and precede blind observation; the last two add source/reference evidence before assessment. Rates and frame caps refer to tool inputs, separately from VLM sampling.}
    \label{tab:evaluation_tools}
    \small
    \renewcommand{\arraystretch}{1.15}
    \begin{tabular}{@{}>{\raggedright\arraybackslash}p{0.20\linewidth}>{\raggedright\arraybackslash}p{0.57\linewidth}r@{}}
        \toprule
        Tool & Evidence and implementation & fps / cap \\
        \midrule
        Feature drift & DINOv2-base~\citep{oquab2024dinov2}: distance of normalized frame features from the generated first frame. & 4 / 32 \\
        Perceptual change & LPIPS-AlexNet~\citep{zhang2018lpips}: adjacent-frame differences and peaks above 0.3. & 8 / 32 \\
        Optical flow & RAFT-Small~\citep{teed2020raft}: motion magnitude and its temporal variation. & 4 / 32 \\
        Subject masks & SAM~2 Hiera Tiny~\citep{ravi2025sam2}: subject area and centroid over sampled frames. & 4 / 32 \\
        Subject similarity & DINOv2-base cosine similarities between generated subject crops and source/reference first-frame crops. & 4 / 32 \\
        Leakage probe & Grounding DINO Tiny~\citep{liu2024groundingdino}: localized detections of reference-specific entities. & 2 / 8 \\
        \bottomrule
    \end{tabular}
\end{table}

\subsubsection{Targeted Review: Resolving Uncertain Evidence}

\paragraph{Review selection.}
A dimension is flagged when its assessment or confidence is missing, its confidence is below 0.7, or its evidence label is \texttt{partial}.
RL is additionally flagged when its initial score is below 0.5 and the leakage probe supplies a bounding box with detection confidence at least 0.6, even if the judge declares high confidence.
This additional check addresses a specific failure mode: a strong object-detection response can lead to a leakage penalty for an entity that is absent from the video.
If no dimension is flagged, the initial assessments are final.

\paragraph{Leakage evidence and visual verification.}
The initial scoring prompt uses three detection bands.
A peak below 0.4 suggests RL of at least 0.85; a peak in $[0.4,0.6)$ is treated as ambiguous, with RL below 0.7 requiring visible confirmation; a peak of at least 0.6 suggests RL at most 0.4 and leads to the additional review rule above.
These bounds are instructions to the initial judge.
During review, a flagged RL dimension receives an automatic close-up when a localized detection of confidence at least 0.4 is available.
We crop the strongest detection's region over a window extending 0.6\,s before and after its sampled time, clipped to the video boundaries.
The reviewer checks whether the named entity is visible in this clip and the full video, and may revise the initial penalty accordingly.

\paragraph{Inspection actions and stopping.}
Recent visual reasoning systems make spatial and temporal inspection explicit~\citep{su2025pixelreasoner,zheng2026deepeyes}.
The agent can replay a temporal interval during observation and inspect a spatially cropped interval during review.
It examines the selected clips alongside the original stage inputs.
Observation and review each allow at most two additional calls, with at most two requested clips executed per round; an empty action list ends inspection early.
Automatic leakage verification is attached before the first review call and does not consume this optional action budget.

\paragraph{Selective score revision.}
Review re-examines only the flagged dimensions using their initial assessments and the additional visual evidence.
The prompt asks it to retain the score when evidence remains ambiguous and explain that ambiguity.
Let $q_d^{\mathrm{cmp}}$ and $q_d^{\mathrm{rev}}$ denote the initial and reviewed assessments for dimension $d$, and let $\mathcal{U}$ contain the flagged dimensions.
The final assessment is
\begin{equation}
    q_d^{\mathrm{final}}=
    \begin{cases}
        q_d^{\mathrm{rev}}, & d\in\mathcal{U}\ \text{and a reviewed assessment is available},\\
        q_d^{\mathrm{cmp}}, & \text{otherwise}.
    \end{cases}
    \label{eq:agent_review_merge}
\end{equation}
Assessments of unflagged dimensions remain unchanged.
The four final scores are reported separately.

\paragraph{Review example.}
The inspection in Figure~\ref{fig:evaluation_agent} illustrates this process on a generated clip in which a luminous contour appears on a man's hand and forearm, then fades.
The reference-entity detector proposes a \emph{chisel} with confidence 0.643, and the initial judge assigns RL $=0.300$.
The resulting review inspects a crop of the detected region over 0--1.1\,s, finds no visible chisel, and revises RL to 1.000.
SF, SRD, and TC retain their initial assessments.
The sequence illustrates how localized visual evidence can overturn a detector-induced penalty.

\subsubsection{Tool Configuration and Reproducibility}

\paragraph{Evidence extraction.}
Table~\ref{tab:evaluation_tools} lists the six tools and their sampling budgets.
Feature drift is the Euclidean distance between normalized DINOv2 frame features and the generated first-frame feature.
The tool summarizes its final 20\% as a plateau estimate and reports the first crossing of 30\% of that estimate when the plateau exceeds $10^{-3}$.
Subject masks start from a center-point prompt and use the previous mask's padded bounding box to prompt the next sampled frame, returning to the center prompt if the mask is lost.
Similarity features use subject boxes padded by 10\%, with a full-frame fallback when a usable box is unavailable.
For leakage detection, a separate call to the same VLM extracts up to eight candidate entities from the reference first frame.
Entities appearing in the target caption and generic terms for body parts, clothing, scenery, lighting, and broad subject classes are filtered before detection.
The judge receives curve summaries and detection results as structured text; these measurements provide cues whose interpretation also depends on the visible effect and motion.

\paragraph{Inference settings.}
All agent stages use 4\,fps VLM video sampling and temperature 0.3.
Response budgets are 900 tokens for observation, 1,500 for assessment or review, and 200 for reference-entity extraction.
Inspection clips are sampled at 8\,fps with at most 32 frames; crops are enlarged twofold with bicubic interpolation before the usual VLM video sampling.

\subsection{VBench, Aggregation, and Inference Timing}
\label{app:evaluation_aggregation}

\paragraph{VBench on the fixed test inputs.}
We compute the five quality dimensions in Section~\ref{sec:evaluation_criteria} on the generated videos using the official VBench implementations~\citep{huang2024vbench}.
Each metric retains its official decoding and preprocessing; imaging quality uses the default setting that limits the longer side to 512 pixels.
Subject and background consistency retain the official frame-pair-weighted aggregation, while motion smoothness, aesthetic quality, and imaging quality use video means.
Per-video MUSIQ values are divided by 100 to match VBench's aggregate imaging-quality scale.
These are VBench component metrics on our transfer inputs, distinct from the standard VBench prompt-suite leaderboard.

\paragraph{Reporting.}
The main results cover all 2,004 cases: direct and agent scores use an equal-weight case mean on their original scales, and VBench follows the aggregation rules above.
Cross-evaluator comparisons use the cases with successful scores from every evaluator.
All dimensions are reported separately.

\paragraph{Average rank.}
Within each direct evaluator, we rank the same eight methods in Table~\ref{tab:main_comparison} by their unrounded case-mean score on each of EF, SP, TC, RD, VQ, and EL.
Rank 1 is best, and exact ties receive the average of the occupied ranks.
Avg.\ Rank is the equal-weight mean of these six ranks, computed separately for each evaluator.
It summarizes relative standing among the listed methods; the accompanying dimension scores retain the size of performance differences.

\paragraph{Inference latency.}
We measure ten fixed cases three times each after two warm-up runs per model on each active GPU worker.
Each video contains 49 frames at $832\times480$ and 16\,fps and is generated on one NVIDIA A100 80GB GPU with CPU offloading.
CUDA synchronization brackets resizing, text/image/reference encoding, denoising, VAE decoding, and conversion to CPU uint8 frames.
Model loading, input reading and validation, and MP4 writing are excluded.
For each repetition, we reset the sampling seed and recompute the conditions.
Methods retain native precision, samplers, CFG, VAE tiling, and offloading implementations, with TF32 disabled.
We use eight independent GPUs on a shared host, each generating one video at a time.
We average repetitions within cases, then across cases.
Conditioned denoiser evaluations count each guidance branch, including those batched into one forward call, separately from sampling steps and forward calls.

\section{Additional Experimental Results}
\label{app:experiments}

\subsection{Implementation and Sampling Configurations}
\label{app:experiment_settings}

\paragraph{Four-stage training configuration.}
All four stages use a per-device micro-batch of one target--reference pair.
Training clips contain 49 frames at $832\times480$, and we use BF16 mixed precision.
Stages~I, III, and IV use an initial learning rate of $10^{-6}$, including both the student and auxiliary score network in Stage~IV.
Stage~II uses $10^{-4}$ for the gate parameters and $10^{-3}$ for the signed amplitudes.
Table~\ref{tab:training_configuration} summarizes the training updates and parallel configuration; gradient accumulation is one throughout.
Stages~I--III each use 64 A100 GPUs.
Stage~IV uses 8-way sequence parallelism within each of ten data-parallel replicas, giving a global batch of ten across 80 A100 GPUs.

\begin{table}[t]
\centering\small
\setlength{\tabcolsep}{5pt}
\caption{Four-stage training settings. DP and SP denote data and sequence parallelism. Updates in Stage~IV count student updates; the auxiliary score network receives five updates per student update.}
\label{tab:training_configuration}
\begin{tabular*}{\linewidth}{@{\extracolsep{\fill}}lrrrrr@{}}
\toprule
Stage & Updates & A100 GPUs & DP & SP & Global batch \\
\midrule
I: Reference adaptation & 6,000 & 64 & 64 & 1 & 64 \\
II: Modulation calibration & 6,000 & 64 & 64 & 1 & 64 \\
III: Multi-source guidance & 6,000 & 64 & 64 & 1 & 64 \\
IV: Few-step distillation & 600 & 80 & 10 & 8 & 10 \\
\bottomrule
\end{tabular*}
\end{table}

\paragraph{Compared implementations.}
VAP uses the released Wan2.1-based model with guidance 5.
VFXMaster uses its released CogVideoX-based in-context conditioning checkpoint after 40,000 training updates, with dynamic text guidance 6 and no per-case adaptation.
RefVFX uses the public reimplementation linked by its project, with Wan2.1-FLF2V-14B-720P and the released step-10,000 adapter.\footnote{The implementation identifies itself as an unofficial reimplementation: \url{https://github.com/maxwelljones14/refVFX}.}
We evaluate it with 50 sampling steps, text guidance 6, and reference guidance 2.
RefVFX+CausVid adds the CausVid adapter and uses six steps with the same guidance scales.
The RefVFX interface conditions on the source image, reference video, and target text; it does not separately consume the reference caption.

\paragraph{Reveris and the conditioning variants.}
The teacher uses 50 steps with the three scales $(4,5,2)$; the student uses four fully conditioned steps of Eq.~(\ref{eq:student_sampling}).
The modulation variants in Table~\ref{tab:main_comparison} are separately trained models with the specified conditioning designs.
The model without the prior retains the designated reference-interaction blocks, while the model without gating learns signed amplitudes for the temporal-variation prior.

\paragraph{Distillation configuration.}
The student and auxiliary score network are initialized from the Stage~III teacher.
We use weight decay $10^{-4}$, cosine learning-rate scheduling with 100 warm-up steps, and five auxiliary updates per student update.
The results in this paper use the checkpoint after 600 student updates.
All DiT parameters of both networks are trainable; the teacher remains frozen.
The student and auxiliary network optimize Eqs.~(\ref{eq:dmd_surrogate}) and~(\ref{eq:fake_score_loss}), respectively.
For \emph{Reveris w/o prior + DMD}, we apply the same distillation procedure to the interaction-only model, initializing its student and auxiliary network from that teacher.
Both distilled models are evaluated after 600 student updates with four fully conditioned sampling steps.

\paragraph{Inference cost.}
In Table~\ref{tab:efficiency}, each CFG branch counts as a conditioned evaluation, including VFXMaster's two branches batched into one forward call.
The ratio of mean teacher latency to mean student latency is 22.815, with a paired 95\% bootstrap interval of $[22.680,22.948]$ over the ten case means.
Each case mean averages three measured repetitions.

\begin{figure}[t]
    \centering
    \includegraphics[width=\linewidth]{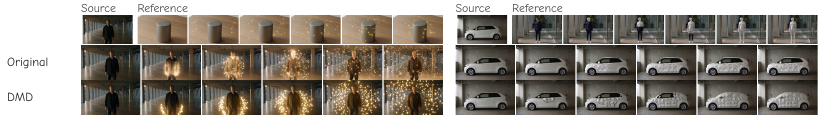}
    \caption{The 50-step teacher (Original) and four-step student (DMD) on firefly swarm and origami faceting. Each pair uses matching inputs and frame indices.}
    \label{fig:distillation_comparison}
\end{figure}

\subsection{Paired Distillation Analysis}
\label{app:distillation_uncertainty}

Using GPT-5.6 Sol scores, we group the 2,004 matched teacher/student outputs by their 1,439 distinct reference videos.
Each bootstrap replicate samples 1,439 reference-video groups with replacement, retaining all cases and paired method scores within each selected group.
We then compute the student-minus-teacher mean difference over the resampled cases, giving every case equal weight.
Table~\ref{tab:distillation_uncertainty} reports the 2.5th and 97.5th percentiles over 5,000 replicates under the fixed judging protocol.
The intervals quantify variation across reference-video groups, conditional on the generated outputs and evaluator scores.
Figure~\ref{fig:distillation_comparison} complements these aggregate scores with matched generations: both models produce an emerging firefly swarm around the person and progressive faceting of the car's surface.

\begin{table}[t]\centering\small
\setlength{\tabcolsep}{4pt}
\caption{Paired student-minus-teacher GPT-5.6 Sol differences on all 2,004 cases with 95\% percentile bootstrap intervals. We resample reference-video groups with replacement 5,000 times, retaining all paired cases within each selected group.}
\label{tab:distillation_uncertainty}
\begin{tabular}{@{}lrrr@{}}
\toprule
Metric & Teacher & Student & Difference [95\% CI] \\
\midrule
EF & 3.073 & 3.110 & +0.037 [-0.007, +0.082] \\
SP & 3.628 & 3.700 & +0.072 [+0.032, +0.113] \\
VQ & 3.249 & 3.392 & +0.143 [+0.114, +0.174] \\
\bottomrule\end{tabular}\end{table}

\paragraph{Reference conditioning after distillation.}
We apply the same DMD procedure to the model without the prior and compare its four-step student with Reveris after 600 student updates.
Table~\ref{tab:conditioning_distillation} reports all six GPT-5.6 Sol dimensions on 2,004 cases, with the same paired reference-group bootstrap used above.
Adaptive conditioning raises EF from 2.935 to 3.110, TC from 3.365 to 3.468, and VQ from 3.287 to 3.392; the paired 95\% intervals are positive for all three gains.
SP, RD, and EL differ by at most 0.014, with intervals that include zero.
The EF advantage is 0.146 before distillation and 0.176 afterward, showing that stronger reference fidelity persists when both conditioning designs receive the same DMD procedure.

\begin{table}[t]
\centering\small
\setlength{\tabcolsep}{4pt}
\caption{Reference conditioning after DMD on 2,004 cases, evaluated by GPT-5.6 Sol (0--5). Both models use four sampling steps after 600 student updates. Differences are Reveris minus w/o prior + DMD; brackets give paired 95\% intervals from 5,000 reference-group bootstrap replicates.}
\label{tab:conditioning_distillation}
\begin{tabular*}{\linewidth}{@{\extracolsep{\fill}}lrrr@{}}
\toprule
Metric & Reveris w/o prior + DMD & Reveris (Ours) & Difference [95\% interval] \\
\midrule
EF & 2.935 & \textbf{3.110} & +0.176 [+0.136, +0.215] \\
SP & 3.698 & \textbf{3.700} & +0.001 [-0.034, +0.037] \\
TC & 3.365 & \textbf{3.468} & +0.103 [+0.068, +0.138] \\
RD & \textbf{4.988} & 4.982 & -0.005 [-0.013, +0.002] \\
VQ & 3.287 & \textbf{3.392} & +0.104 [+0.075, +0.132] \\
EL & 3.878 & \textbf{3.892} & +0.014 [-0.032, +0.058] \\
\bottomrule
\end{tabular*}
\end{table}

\subsection{Robustness to Evaluator Choice}
\label{app:judge_robustness}

Our main comparison uses GPT-5.6 Sol as the direct evaluator.
Following recent evaluations that check conclusions with alternative judges~\citep{qian2025giebench,lei2026dacomp}, we examine whether the method rankings and teacher--student trends persist under Gemini 3 Flash Preview and Seed 2.0 Lite.
All three apply the six-axis rubric to the same generated outputs; their configurations are specified in Section~\ref{app:evaluation_judges}.

\paragraph{Common evaluation set.}
GPT-5.6 Sol and Seed score all 2,004 cases for each of the eight methods in Table~\ref{tab:main_comparison}.
Gemini has valid scores for 2,002 cases per method, with the same two cases missing throughout.
All comparisons in this subsection use the 2,002 cases scored by all three evaluators for every method.
Table~\ref{tab:alternative_judges} reports the alternative-evaluator means on this common set.

\begin{table}[t]
\centering\small
\setlength{\tabcolsep}{4pt}
\renewcommand{\arraystretch}{1.04}
\caption{Alternative Direct VLM scores on the same 2,002 cases for all eight methods. Higher 0--5 scores and lower Avg.\ Rank are better; best and second-best displayed values within each evaluator are bold and underlined. Avg.\ Rank averages the six dimension ranks.}
\label{tab:alternative_judges}
\begin{tabular*}{\linewidth}{@{\extracolsep{\fill}}lrrrrrrr@{}}
\toprule
Method & EF & SP & TC & RD & VQ & EL & Avg.\ Rank$\downarrow$ \\
\midrule
\multicolumn{8}{@{}l}{\textit{Gemini 3 Flash Preview}} \\
\midrule
VAP & 3.107 & 3.531 & 3.178 & 4.898 & 3.211 & 3.639 & 7.50 \\
VFXMaster & 3.778 & 3.734 & 3.321 & 4.885 & 3.170 & 4.038 & 5.83 \\
RefVFX & 3.529 & 3.665 & 3.277 & 4.932 & 3.165 & 3.870 & 6.83 \\
RefVFX+CausVid & 3.683 & 3.960 & 3.593 & 4.938 & 3.396 & 4.046 & 4.00 \\
Reveris w/o prior & 3.764 & 3.935 & 3.623 & 4.935 & 3.494 & 4.133 & 3.67 \\
Reveris w/o gate & 3.230 & 3.804 & 3.429 & \underline{4.948} & 3.328 & 3.980 & 5.00 \\
Reveris Teacher & \underline{3.893} & \underline{4.098} & \underline{3.737} & 4.942 & \underline{3.662} & \underline{4.217} & \underline{2.17} \\
Reveris (Ours) & \textbf{3.955} & \textbf{4.221} & \textbf{3.874} & \textbf{4.960} & \textbf{3.843} & \textbf{4.360} & \textbf{1.00} \\
\midrule
\multicolumn{8}{@{}l}{\textit{Seed 2.0 Lite}} \\
\midrule
VAP & 2.813 & 3.889 & 4.019 & \underline{4.998} & 3.832 & 3.832 & 6.83 \\
VFXMaster & 3.404 & 4.158 & 4.168 & 4.993 & 3.781 & 4.269 & 5.67 \\
RefVFX & 2.972 & 4.041 & 4.135 & \underline{4.998} & 3.739 & 4.092 & 6.17 \\
RefVFX+CausVid & 3.110 & 4.211 & 4.347 & 4.997 & 3.868 & 4.098 & 4.67 \\
Reveris w/o prior & 3.357 & 4.221 & 4.385 & 4.996 & 3.995 & 4.319 & 3.50 \\
Reveris w/o gate & 2.965 & 4.141 & 4.310 & 4.995 & 3.940 & 4.287 & 5.33 \\
Reveris Teacher & \underline{3.527} & \underline{4.338} & \underline{4.488} & 4.994 & \underline{4.114} & \underline{4.411} & \underline{2.83} \\
Reveris (Ours) & \textbf{3.700} & \textbf{4.435} & \textbf{4.614} & \textbf{4.999} & \textbf{4.269} & \textbf{4.556} & \textbf{1.00} \\
\bottomrule
\end{tabular*}
\end{table}

\paragraph{Stable comparisons across different score scales.}
Among these eight methods, Reveris ranks first on all six dimensions under every evaluator, giving Avg.\ Rank 1.00 for GPT-5.6 Sol, Gemini, and Seed 2.0 Lite.
The EF rankings agree exactly: model-level Spearman $\rho$ is 1.000 for every evaluator pair, with reference-group bootstrap 95\% intervals of $[0.952,1.000]$.
SP, TC, and VQ correlations are at least 0.952; EL ranges from 0.857 to 0.952 (Table~\ref{tab:judge_agreement}).
The adaptive teacher exceeds both modulation ablations on EF, SP, and VQ under every evaluator.
Thus, the comparisons support adaptive reference conditioning and the four-step model across evaluator choices despite differences in absolute score levels.

\paragraph{Method rankings and individual scores.}
Model-level correlation compares eight method means, whereas video-level correlation compares 16,016 paired scores before aggregation.
We report both, together with quadratic-weighted Cohen's $\kappa$ for agreement on the ordinal 0--5 scale.
Video-level EF correlations range from 0.583 to 0.720: stable method rankings do not imply interchangeable individual judgments.
These analyses establish cross-evaluator consistency, rather than alignment with human ratings.

\begin{table}[t]
\centering\small
\setlength{\tabcolsep}{4pt}
\caption{Cross-evaluator agreement on the common 2,002 cases. Method-level Spearman $\rho$ uses eight method means; video-level $\rho$ and quadratic-weighted Cohen\textquotesingle s $\kappa$ use all 16,016 paired output scores. Sol, Gemini, and Seed denote GPT-5.6 Sol, Gemini 3 Flash Preview, and Seed 2.0 Lite.}
\label{tab:judge_agreement}
\begin{tabular*}{\linewidth}{@{\extracolsep{\fill}}lrrrrrr@{}}
\toprule
Evaluator pair & EF & SP & TC & RD & VQ & EL \\
\midrule
\multicolumn{7}{@{}l}{\textit{Method-level Spearman $\rho$}} \\
Sol / Gemini & 1.000 & 0.952 & 0.976 & 0.690 & 0.976 & 0.857 \\
Sol / Seed & 1.000 & 1.000 & 0.976 & 0.405 & 0.952 & 0.952 \\
Gemini / Seed & 1.000 & 0.952 & 1.000 & 0.238 & 0.976 & 0.905 \\
\midrule
\multicolumn{7}{@{}l}{\textit{Video-level Spearman $\rho$}} \\
Sol / Gemini & 0.602 & 0.553 & 0.497 & 0.187 & 0.533 & 0.526 \\
Sol / Seed & 0.720 & 0.611 & 0.484 & 0.149 & 0.550 & 0.592 \\
Gemini / Seed & 0.583 & 0.541 & 0.461 & 0.125 & 0.528 & 0.501 \\
\midrule
\multicolumn{7}{@{}l}{\textit{Video-level weighted $\kappa$}} \\
Sol / Gemini & 0.498 & 0.532 & 0.471 & 0.204 & 0.476 & 0.547 \\
Sol / Seed & 0.672 & 0.523 & 0.284 & 0.148 & 0.369 & 0.553 \\
Gemini / Seed & 0.583 & 0.558 & 0.363 & 0.089 & 0.465 & 0.578 \\
\bottomrule
\end{tabular*}
\end{table}

\begin{samepage}
\paragraph{Reference disentanglement and score saturation.}
RD receives the maximum score on 97.98\% of outputs under GPT-5.6 Sol, 95.61\% under Gemini, and 99.79\% under Seed.
Its model-level correlations are consequently less stable (0.238--0.690), and individual-score correlations are low (0.125--0.187).
RD retains equal weight in Avg.\ Rank; our interpretation of transfer quality centers on the non-saturated EF, SP, and VQ dimensions.\par
\end{samepage}

\paragraph{Distillation under alternative evaluators.}
Table~\ref{tab:judge_distillation} compares the student and teacher on the common cases, using 5,000 paired bootstrap replicates over their 1,438 reference-video groups.
SP and VQ improve under all three evaluators, with positive 95\% intervals.
Mean EF is also higher under each evaluator, although its intervals include zero for GPT-5.6 Sol and Gemini.
Together with the $22.8\times$ latency reduction, these results support few-step transfer that retains strong effect fidelity while improving source preservation and visual quality.
Bootstrap resampling preserves paired method and evaluator scores within each reference group, with generated outputs and judgments held fixed.

\begin{table}[t]
\centering\small
\setlength{\tabcolsep}{3pt}
\caption{Student-minus-teacher differences across evaluators on the same 2,002 cases. Brackets give paired 95\% intervals from 5,000 reference-video-group bootstrap replicates.}
\label{tab:judge_distillation}
\begin{tabular*}{\linewidth}{@{\extracolsep{\fill}}lrrr@{}}
\toprule
Evaluator & EF & SP & VQ \\
\midrule
GPT-5.6 Sol & +0.038 [-0.007, +0.083] & +0.072 [+0.033, +0.114] & +0.143 [+0.114, +0.173] \\
Gemini & +0.062 [-0.008, +0.131] & +0.123 [+0.065, +0.183] & +0.181 [+0.128, +0.234] \\
Seed 2.0 Lite & +0.172 [+0.114, +0.232] & +0.097 [+0.053, +0.142] & +0.155 [+0.117, +0.193] \\
\bottomrule
\end{tabular*}
\end{table}

\subsection{Reference Modulation Diagnostics}
\label{app:reference_modulation_diagnostics}

We compare a separately trained mean-prior model with inference-time changes to the Stage~III teacher.
\emph{Mean prior + learned gate} starts from the shared Stage~I checkpoint and uses the mean reference-change prior throughout Stages~II and III, retaining the learned signed amplitudes and target-conditioned gates.
The mean is computed separately for each reference video and broadcast over its tokens.
For the inference-time controls, \emph{Mean prior} replaces the trained teacher's normalized reference-change map with its average over reference tokens.
\emph{Shuffled prior} permutes the token positions while preserving the map's values; we show three permutations with seeds 101, 202, and 303.
The inference-time controls keep all teacher parameters fixed.
All rows use the same source image, target prompt, paired reference video and caption, sampling seed, 50 sampling steps, and guidance scales $(4,5,2)$.

\begin{figure}[!ht]
    \centering
    \includegraphics[width=\linewidth]{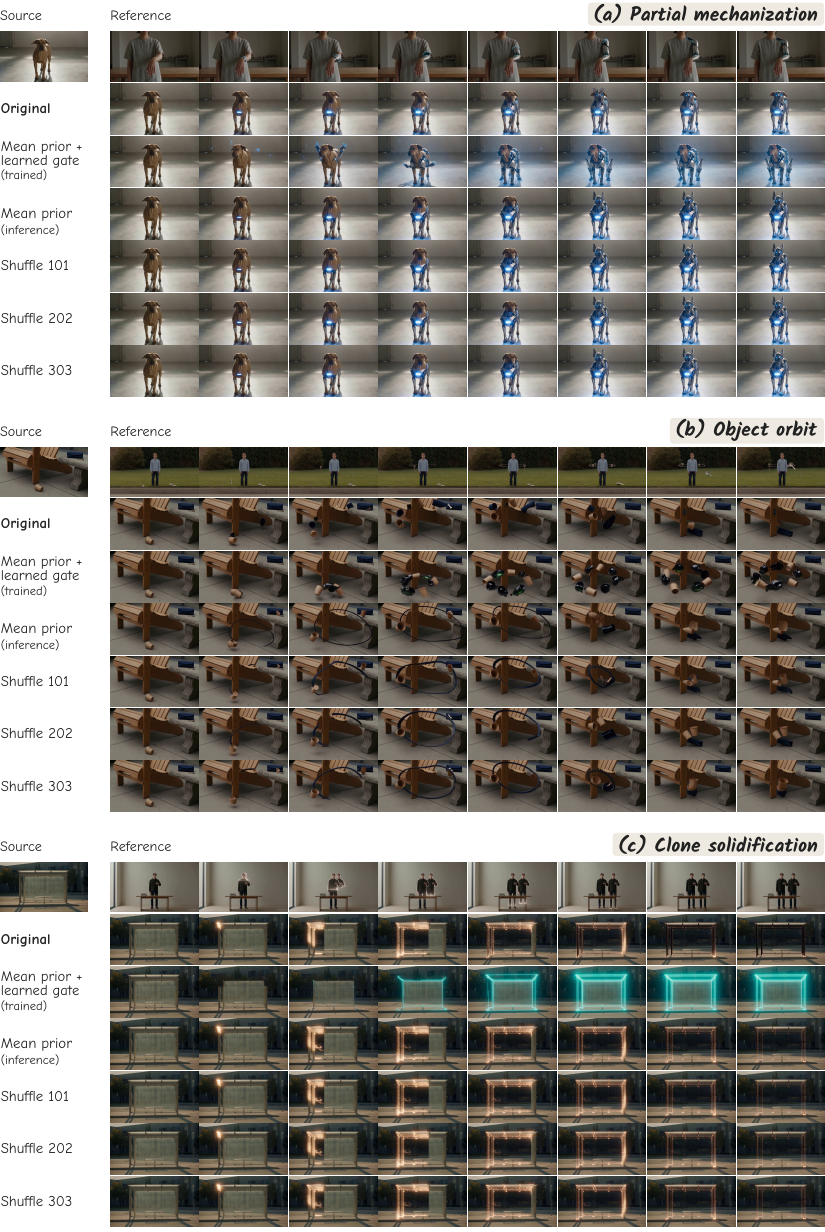}
    \caption{Reference-modulation comparisons. Mean prior + learned gate is trained through Stages~II--III from shared Stage~I; Mean prior and Shuffle modify the teacher at inference. Rows show eight matched frames.}
    \label{fig:reference_modulation_diagnostics}
\end{figure}

Figure~\ref{fig:reference_modulation_diagnostics} shows three examples.
During partial mechanization, the original map better preserves the dog's floppy ears and head shape than the inference-time mean and shuffled priors, which produce pointed ears and a more angular robotic head.
For object orbit, these inference-time controls introduce elongated dark bands; the shuffled variants also deform the cups.
In clone solidification, the original produces a more solid frame toward the end, while these controls retain luminous outlines.
These differences recur across the three permutations, illustrating sensitivity to the spatial and temporal placement of reference-change cues in these examples.
The separately trained mean-prior model also introduces additional orbiting objects and retains bright outlines in the clone-solidification example.

\clearpage

\clearpage
\subsection{Paired Reference Control}
\label{app:reference_control}

Figure~\ref{fig:reference_control} compares two generations from the same source image and target prompt.
Both use the four-step student with sampling seed 42 and identical inference settings, producing 49 frames at $832\times480$ and 16\,fps.
The changed condition is the reference video together with its corresponding caption: one depicts leftward flight over a field, and the other depicts rightward flight from a snowy clearing.
This preserves the model's paired video--caption input interface.
The target description specifies the subject, setting, takeoff, and horizontal flight while leaving the left/right direction open.
The generated woman transitions from standing to opposite head-first flight directions while retaining her source clothing and outdoor setting.
Thus, this example illustrates how the paired reference conditions steer the realization of a shared target description.

The figure shows output frames 0, 12, 24, 36, and 48 for both generations, and reference frames sampled uniformly over each full clip.
The exact target and reference descriptions are reproduced below.

\paragraph{Shared target prompt.}
A woman with light brown hair tied back, wearing a light blue shirt, dark cropped trousers, and dark shoes, stands on a garden lawn. She lifts off the ground, her body gradually tilting and extending from an upright stance into a nearly horizontal, head-first flying posture with her legs trailing behind. She flies through the garden with clear sideways displacement, remaining visibly separated from the grass below. Her shirt and hair move gently with her flight. Trees, a low brick wall, and a house shift relative to her as she moves through the outdoor space. The takeoff and sustained airborne movement unfold in one continuous shot.

\paragraph{Reference caption for leftward flight.}
A young woman wearing a long white sleeveless wedding dress, a small tiara, and white shoes stands among tall golden grasses at sunset. She holds a bouquet with a long red ribbon. The woman leans toward the left side of the image and reaches forward as her feet lift clear of the grass. Her body extends into a nearly horizontal flying posture, with her head leading toward screen left and her feet trailing on the right. She glides leftward above the field, her dress and ribbon streaming behind her. The camera tracks her movement while the low sun and open grassland remain visible.

\paragraph{Reference caption for rightward flight.}
A young woman with short dark hair and a dark cap stands in a snowy outdoor clearing, wearing a white top beneath an open camouflage jacket. She leans forward toward the right side of the image and extends her arms slightly behind her. Her body lifts off the ground and straightens into a horizontal flying posture. She flies head-first toward screen right, with her legs trailing toward the left, and gains height as the camera tracks alongside her. Her jacket and hair move with the flight. The snowy ground gives way to a view across evergreen treetops and distant hills as she continues into the air.

\clearpage
\begin{figure}[t]
    \centering
    \includegraphics[width=\linewidth]{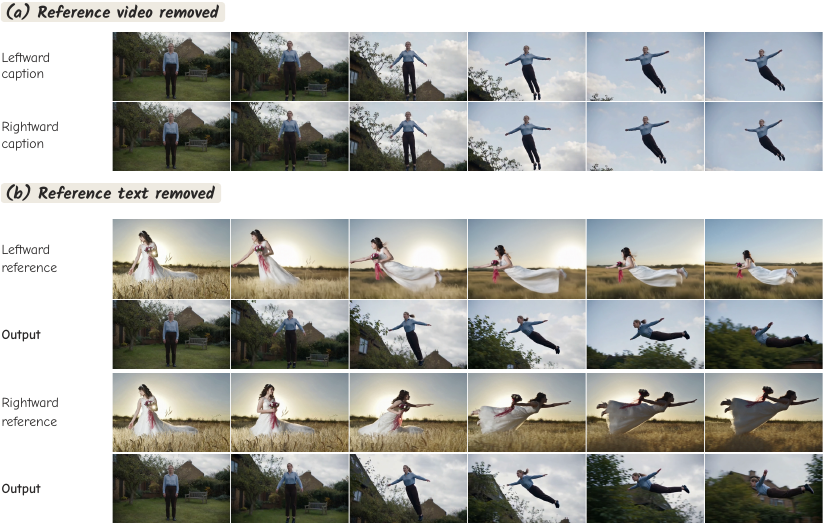}
    \caption{Two reference-input removal probes of the four-step student. (a) Left/right reference captions with reference visuals removed. (b) Opposite-flight reference videos with reference text removed. The probes share the source image, target prompt, and seed from Figure~\ref{fig:reference_control}; their reference pairs are specified below.}
    \label{fig:reference_condition_removal}
\end{figure}

\subsection{Reference-Condition Removal}
\label{app:reference_condition_removal}

We examine whether a directional contrast remains when one part of the paired reference condition is absent.
Both probes use the same four-step student, source image, target prompt, and seed as Section~\ref{app:reference_control}, with output frames 0, 10, 19, 29, 38, and 48 shown in Figure~\ref{fig:reference_condition_removal}.
They are inference-time sensitivity tests of the fully conditioned student.

\paragraph{Removing reference visuals.}
We retain the two directional reference captions used in Figure~\ref{fig:reference_control} and replace the reference video's VAE latents, first-frame VAE condition, and image-encoder features with null conditions obtained by encoding zero-valued normalized pixel tensors.
The reference token layout and textual conditioning remain intact.
Despite the opposing directions specified in the captions, both outputs show left-leaning takeoff without the contrasting horizontal flight of the fully conditioned pair.
Thus, the directional captions alone do not reproduce the paired-reference control observed in this example.

\paragraph{Removing reference text.}
This probe uses two flight references initialized from the same image: the original leftward-flying woman in a white dress and a generated rightward-flight counterpart.
We encode an empty reference caption while retaining all reference visual conditions.
Both outputs develop leftward horizontal flight despite the opposite reference directions.
The pair differs from the field/snow references of Figure~\ref{fig:reference_control}; it also yields leftward outputs with a shared, direction-neutral reference caption.
The observation therefore concerns the absence of directional control from this reference pair without individually matched descriptions.

Together, these sequence-level observations support using the video and its matched caption as a joint control input.
The student was distilled with full conditioning, and visual-only reference conditioning is outside the teacher's nested states; these probes characterize sensitivity at inference.

\clearpage
\begin{table}[t]
\centering\small
\setlength{\tabcolsep}{2.5pt}
\renewcommand{\arraystretch}{1.04}
\caption{Guidance-scale sensitivity of the 50-step teacher. Scales are ordered as $(s_{\mathrm{tar}},s_{\mathrm{txt}},s_{\mathrm{vis}})$. Higher is better; best and second-best displayed values within each scoring panel are bold and underlined.}
\label{tab:cfg_ablation}
\begin{tabular*}{\linewidth}{@{\extracolsep{\fill}}lrrrrrr@{}}
\toprule
Guidance scales & EF & SP & TC & RD & VQ & EL \\
\midrule
\multicolumn{7}{@{}l}{\textit{GPT-5.6 Sol} (0--5), $n=2{,}004$} \\
\midrule
$(1,1,1)$ & 2.449 & 3.574 & 3.043 & 4.966 & 2.931 & 3.568 \\
$(4,4,2)$ & 3.045 & \textbf{3.632} & 3.389 & \textbf{4.985} & \underline{3.227} & \textbf{3.744} \\
$(5,5,2)$ & 3.027 & 3.606 & \underline{3.397} & \underline{4.977} & 3.212 & 3.719 \\
$(5,5,5)$ & \textbf{3.099} & 3.541 & 3.327 & 4.967 & 3.162 & 3.643 \\
$(4,5,2)$ (default) & \underline{3.073} & \underline{3.628} & \textbf{3.407} & \underline{4.977} & \textbf{3.249} & \underline{3.734} \\
\bottomrule
\end{tabular*}
\par\vspace{5pt}
\begin{tabular*}{\linewidth}{@{\extracolsep{\fill}}lrrrrrrrrr@{}}
\toprule
 & \multicolumn{4}{c}{Agent (0--1), $n=2{,}004$} & \multicolumn{5}{c}{VBench (0--1), $n=2{,}004$} \\
\cmidrule(lr){2-5}\cmidrule(lr){6-10}
Guidance scales & SF & SRD & TC & RL & SC & BC & MS & AQ & IQ \\
\midrule
$(1,1,1)$ & 0.647 & \underline{0.944} & \textbf{0.865} & \textbf{0.936} & \textbf{0.892} & \textbf{0.924} & \textbf{0.990} & 0.549 & 0.621 \\
$(4,4,2)$ & 0.816 & \textbf{0.947} & \underline{0.863} & \underline{0.934} & \underline{0.850} & \underline{0.904} & 0.986 & 0.558 & \underline{0.627} \\
$(5,5,2)$ & \underline{0.818} & \textbf{0.947} & 0.861 & \underline{0.934} & 0.844 & 0.901 & 0.986 & \textbf{0.561} & \textbf{0.628} \\
$(5,5,5)$ & \textbf{0.822} & 0.941 & 0.837 & 0.933 & 0.839 & 0.898 & 0.982 & 0.556 & 0.626 \\
$(4,5,2)$ (default) & 0.811 & \textbf{0.947} & \underline{0.863} & \textbf{0.936} & \underline{0.850} & \underline{0.904} & \underline{0.987} & \underline{0.559} & \underline{0.627} \\
\bottomrule
\end{tabular*}
\end{table}

\subsection{Multi-Source Guidance Scales}
\label{app:cfg_ablation}

Table~\ref{tab:cfg_ablation} compares five guidance settings with fixed Stage~III weights, 50 sampling steps, and matched evaluation inputs.
We use GPT-5.6 Sol for VLM scoring, consistent with the main evaluation, alongside the agent and VBench; all panels cover 2,004 cases per setting.
By Eq.~(\ref{eq:multisource_cfg}), $(1,1,1)$ retains full conditioning without CFG extrapolation, whereas $(5,5,5)$ applies joint guidance between the endpoint states.

Guidance improves effect realization: GPT-5.6 Sol EF rises from 2.449 at $(1,1,1)$ to 3.073 at $(4,5,2)$.
Increasing only reference-visual guidance, from $(5,5,2)$ to $(5,5,5)$, further raises EF from 3.027 to 3.099, but lowers SP, TC, and VQ; agent TC also falls from 0.861 to 0.837.
Stronger reference-visual guidance therefore introduces a tradeoff between effect fidelity and preservation.
The neighboring $(4,4,2)$ and $(4,5,2)$ are much closer: EF is 3.045 versus 3.073, TC is 3.389 versus 3.407, and VQ is 3.227 versus 3.249, while SP slightly favors $(4,4,2)$ (3.632 versus 3.628).
Although $(4,5,2)$ has the highest mean GPT-5.6 Sol TC and VQ, the small gaps indicate similar aggregate performance in this neighborhood.
Other metrics also favor different settings: $(5,5,5)$ leads agent SF, $(5,5,2)$ leads VBench AQ and IQ, and $(1,1,1)$ leads SC, BC, and MS despite weaker effect fidelity.

The selected sequences in Figure~\ref{fig:cfg_qualitative} show how guidance affects the spatial extent and completion of an effect, complementing the aggregate scores.
For spike growth, $(4,5,2)$ covers the chair with spikes while preserving the surrounding floor; $(4,4,2)$ and $(5,5,2)$ spread spikes across the floor, and $(5,5,5)$ introduces repeating background patterns.
For split and merge, $(4,5,2)$ produces two copies of the cat and reunites them, whereas $(4,4,2)$ and $(5,5,2)$ leave two cats at the end.
For particle disappearance, the same two alternatives generate conspicuous particle clouds but retain the kettle; $(4,5,2)$ disperses it into particles and leaves an empty countertop.
These examples illustrate differences in completing the demonstrated process and preserving unaffected content that are less apparent from the close mean scores.
Together with the quantitative tradeoffs, they support retaining $(4,5,2)$ as our balanced teacher configuration for distillation.

\subsection{Additional Qualitative Comparisons}
\label{app:qualitative_comparisons}

\begin{figure}[t]
    \centering
    \includegraphics[width=\linewidth]{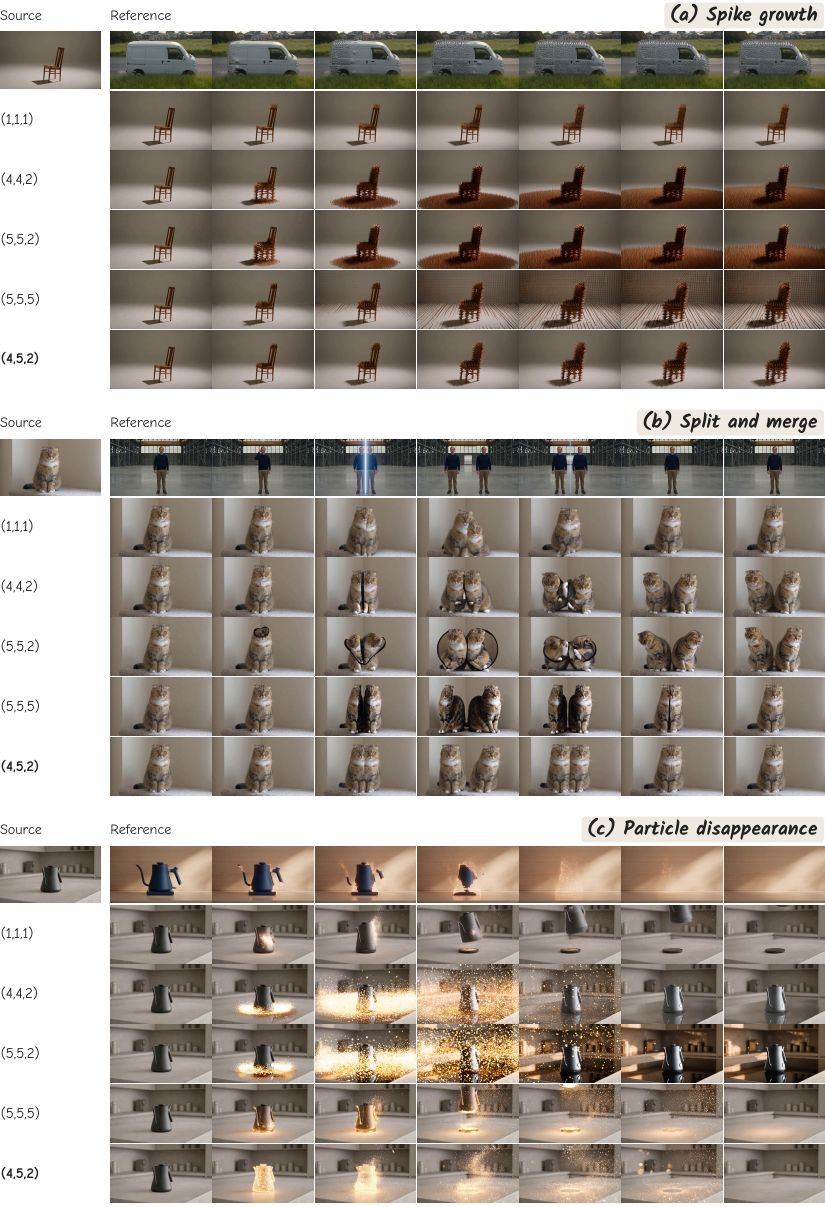}
    \caption{Selected comparisons of five guidance settings with matched inputs and sampling seeds. Rows show the same seven output frame indices; $(4,5,2)$ is our default.}
    \label{fig:cfg_qualitative}
\end{figure}

\begin{figure}[!ht]
    \centering
    \includegraphics[width=\linewidth]{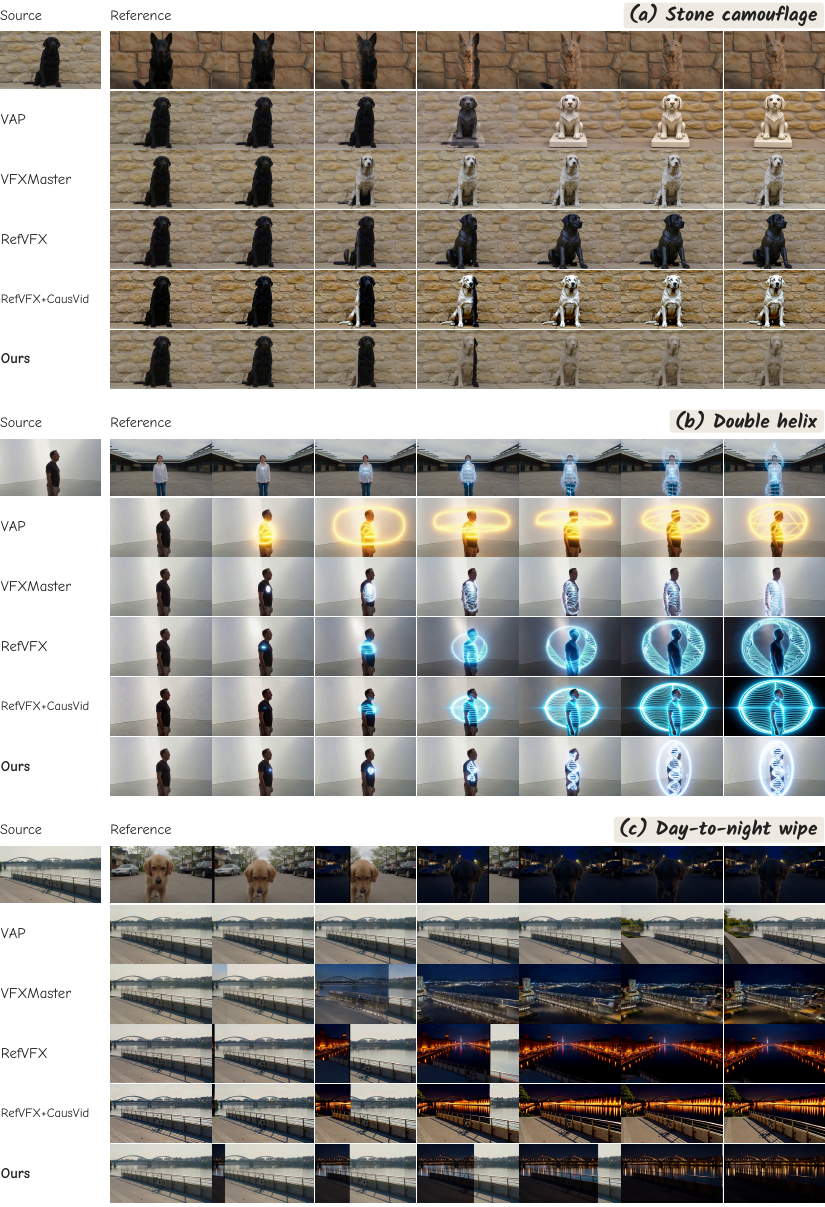}
    \caption{Selected baseline comparisons for stone camouflage, double-helix formation, and day-to-night transitions. All five methods use the same seven output frame indices; reference frames span each demonstration.}
    \label{fig:appendix_baselines_1}
\end{figure}

\begin{figure}[!ht]
    \centering
    \includegraphics[width=\linewidth]{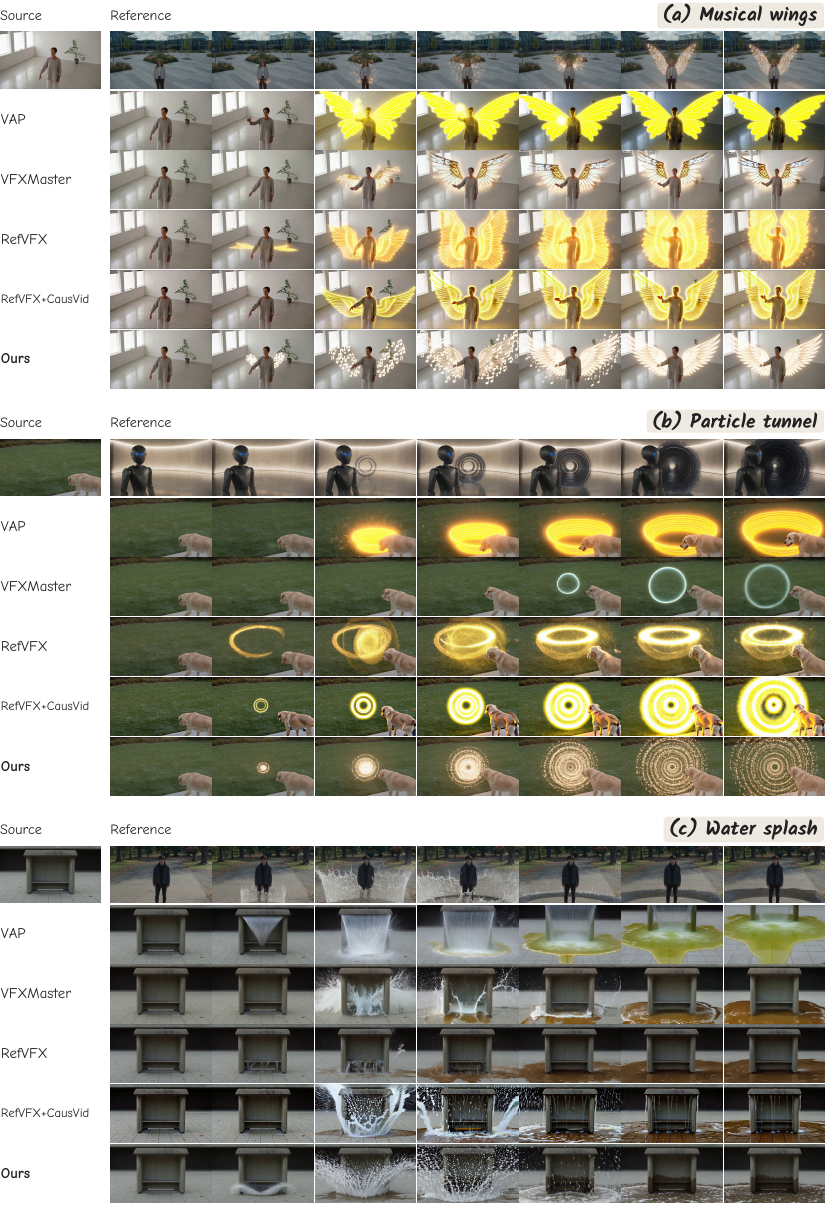}
    \caption{Selected baseline comparisons for musical wings, particle tunnels, and water splashes. The sampling protocol matches Figure~\ref{fig:appendix_baselines_1}.}
    \label{fig:appendix_baselines_2}
\end{figure}

Figure~\ref{fig:cfg_qualitative} presents the guidance comparisons discussed above, with matched inputs, sampling seeds, and output frame indices.
Figures~\ref{fig:appendix_baselines_1} and~\ref{fig:appendix_baselines_2} provide six further baseline comparisons spanning material transformations, scene transitions, structured light, particles, and fluid motion.

\clearpage

\clearpage

\clearpage

\clearpage
\begin{table}[t]
\centering\small
\setlength{\tabcolsep}{2.5pt}
\renewcommand{\arraystretch}{1.04}
\caption{Additional comparisons on 500 EffectData cases. All methods use the same cases. Higher scores and lower Avg.\ Rank are better; best and second-best displayed values are bold and underlined.}
\label{tab:largeeffect500_comparison}
\begin{tabular*}{\linewidth}{@{\extracolsep{\fill}}lrrrrrrrr@{}}
\toprule
 & & \multicolumn{6}{c}{GPT-5.6 Sol (0--5)} & \\
\cmidrule(lr){3-8}
Method & Steps & EF & SP & TC & RD & VQ & EL & Avg.\ Rank$\downarrow$ \\
\midrule
VAP & 50 & 2.432 & 3.094 & 2.828 & \underline{4.990} & 2.572 & 2.784 & 6.92 \\
VFXMaster & 50 & 2.962 & 3.182 & 2.878 & 4.982 & 2.468 & 3.128 & 5.58 \\
RefVFX & 50 & 2.900 & 3.268 & 3.138 & 4.984 & 2.840 & 3.104 & 4.33 \\
RefVFX+CausVid & 6 & 3.030 & 3.264 & \underline{3.344} & 4.986 & \underline{2.986} & 3.126 & 3.33 \\
\midrule
Reveris w/o prior & 50 & 2.776 & 3.158 & 3.022 & 4.966 & 2.616 & 2.930 & 6.00 \\
Reveris w/o gate & 50 & 2.582 & 3.122 & 2.908 & 4.982 & 2.572 & 2.864 & 6.67 \\
Reveris Teacher & 50 & \underline{3.070} & \textbf{3.444} & \underline{3.344} & \textbf{4.992} & \underline{2.986} & \underline{3.320} & \underline{1.92} \\
Reveris (Ours) & 4 & \textbf{3.176} & \underline{3.428} & \textbf{3.370} & \textbf{4.992} & \textbf{3.066} & \textbf{3.392} & \textbf{1.25} \\
\bottomrule
\end{tabular*}
\par\vspace{5pt}
\begin{tabular*}{\linewidth}{@{\extracolsep{\fill}}lrrrrrrrrr@{}}
\toprule
 & \multicolumn{4}{c}{Agent (0--1)} & \multicolumn{5}{c}{VBench (0--1)} \\
\cmidrule(lr){2-5}\cmidrule(lr){6-10}
Method & SF & SRD & TC & RL & SC & BC & MS & AQ & IQ \\
\midrule
VAP & 0.680 & 0.896 & 0.792 & 0.939 & 0.826 & 0.886 & 0.984 & 0.549 & 0.581 \\
VFXMaster & 0.812 & 0.909 & \underline{0.857} & 0.937 & \textbf{0.867} & 0.895 & \textbf{0.987} & 0.549 & 0.608 \\
RefVFX & 0.785 & \underline{0.913} & 0.822 & 0.939 & 0.839 & 0.889 & 0.984 & 0.558 & 0.633 \\
RefVFX+CausVid & 0.820 & \textbf{0.923} & \textbf{0.867} & \underline{0.942} & \textbf{0.867} & \underline{0.898} & 0.984 & \textbf{0.567} & \textbf{0.696} \\
\midrule
Reveris w/o prior & 0.772 & 0.905 & 0.784 & 0.937 & 0.813 & 0.880 & 0.976 & 0.556 & 0.623 \\
Reveris w/o gate & 0.708 & 0.898 & 0.801 & \underline{0.942} & 0.823 & 0.884 & 0.982 & 0.558 & 0.618 \\
Reveris Teacher & \underline{0.822} & \textbf{0.923} & 0.825 & \underline{0.942} & 0.840 & 0.894 & 0.980 & 0.558 & 0.632 \\
Reveris (Ours) & \textbf{0.832} & \textbf{0.923} & 0.846 & \textbf{0.943} & \underline{0.853} & \textbf{0.901} & \underline{0.985} & \underline{0.564} & \underline{0.640} \\
\bottomrule
\end{tabular*}
\end{table}

\section{Additional Evaluation on EffectData}
\label{app:largeeffect}

\paragraph{Setup.}
We supplement the main experiments with 500 cases from EffectData~\citep{yang2026effectmaker}.
Each case pairs the first frame of one video with a different reference video from the same effect category, using separate target and reference descriptions.
All eight methods receive the same case inputs through their respective conditioning interfaces, and produce 49-frame videos with the sampling configurations in Section~\ref{app:experiment_settings}.
All methods use the same descriptions and are evaluated along the same dimensions as in the main comparison.

\paragraph{Quantitative comparison.}
Reveris achieves EF 3.176, SP 3.428, and EL 3.392, exceeding RefVFX+CausVid by 0.146, 0.164, and 0.266, respectively (Table~\ref{tab:largeeffect500_comparison}).
VQ also improves (3.066 versus 2.986), while TC remains close (3.370 versus 3.344).
Reveris has the best Avg.\ Rank at 1.25 and leads agent SF, whereas RefVFX+CausVid obtains higher agent TC (0.867 versus 0.846) and VBench imaging quality.
Compared with its teacher, the four-step student raises EF by 0.106 and VQ by 0.080; SP is 0.016 lower and RD is unchanged.

\begin{figure}[t]
    \centering
    \includegraphics[width=\linewidth]{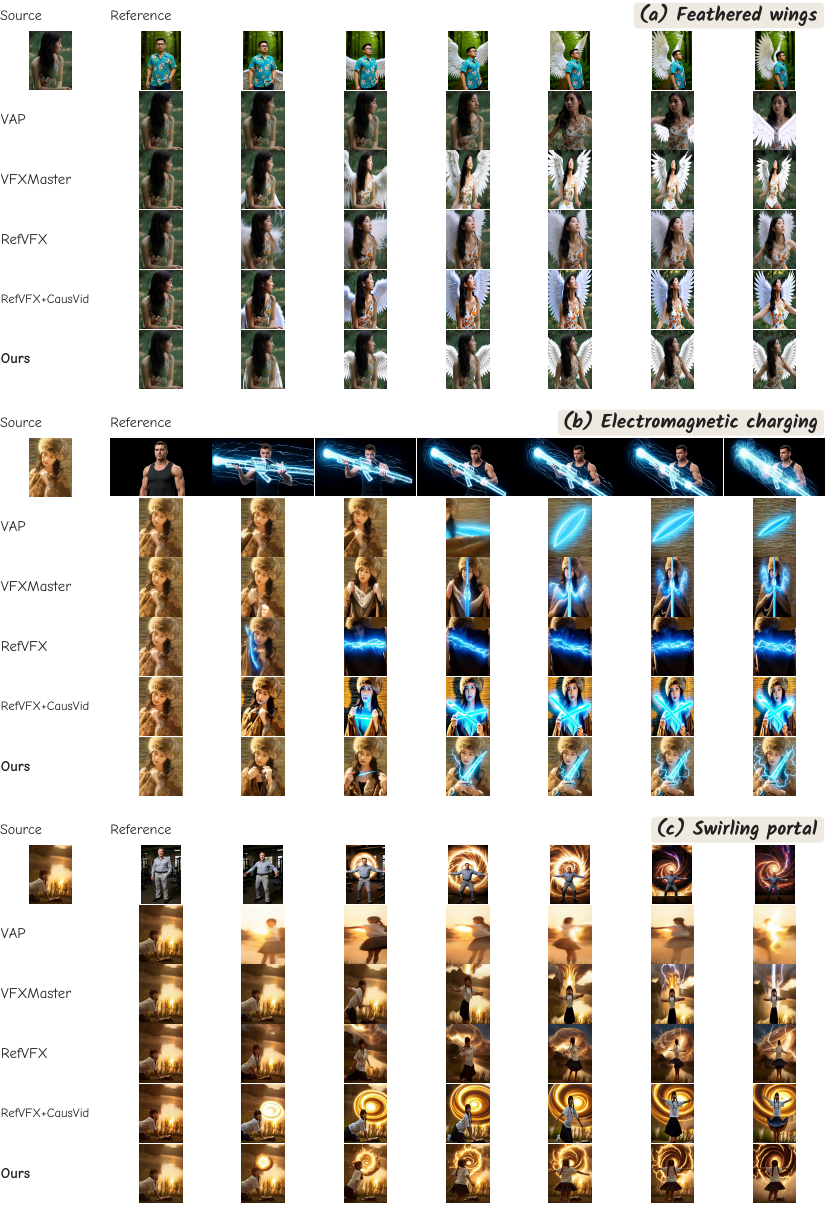}
    \caption{Selected comparisons on EffectData: feathered wings, electromagnetic charging, and a swirling portal. All methods use the same seven output frame indices; reference frames span each demonstration.}
    \label{fig:largeeffect500_comparison}
\end{figure}

\paragraph{Qualitative comparison.}
Figure~\ref{fig:largeeffect500_comparison} compares feathered wings, electromagnetic charging, and a swirling portal.
Reveris unfolds layered feathers while retaining the source portrait's lighting and clothing.
For weapon charging, it forms a single blade with electric arcs; RefVFX produces an electric band, and RefVFX+CausVid produces crossed blades.
In the portal example, Reveris develops a textured spiral behind the subject, while VFXMaster produces lightning and RefVFX forms diffuse storm clouds.

\clearpage

\clearpage
\section{Effect Transfer with Incidental Reference Motion}
\label{app:incidental_reference_motion}

\begin{figure}[!ht]
    \centering
    \includegraphics[width=\linewidth]{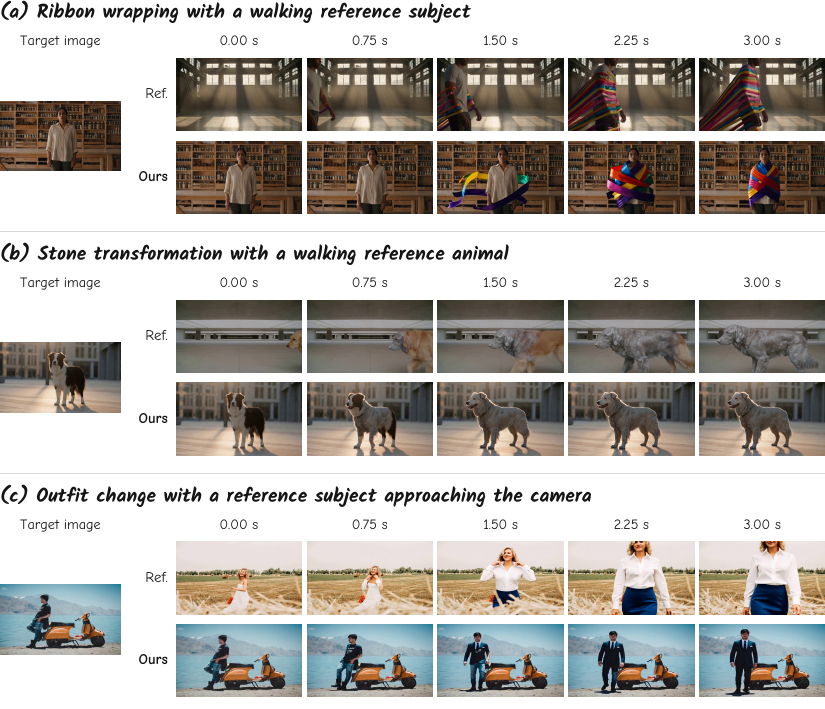}
    \caption{Selected effect-transfer examples with incidental subject motion: walking during ribbon wrapping and stone transformation, and approaching the camera during an outfit change. Each pair shows reference and generated frames at 0, 0.75, 1.50, 2.25, and 3.00\,s; the target image is shown on the left.}
    \label{fig:incidental_subject_motion}
\end{figure}

\begin{figure}[!ht]
    \centering
    \includegraphics[width=\linewidth]{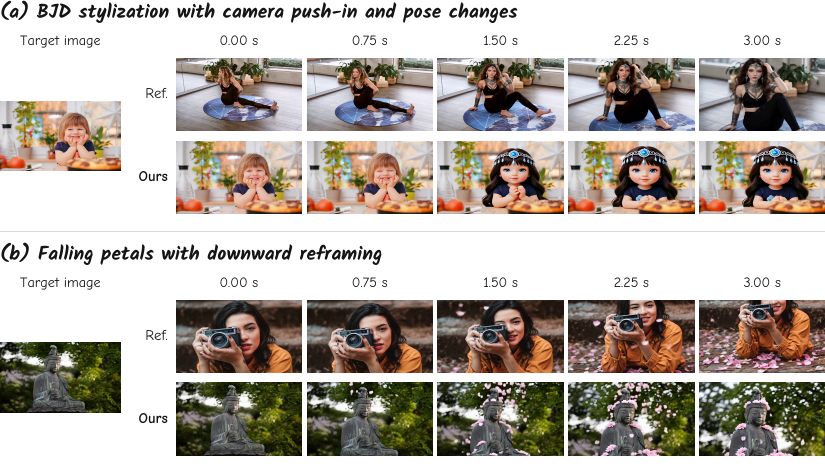}
    \caption{Selected effect-transfer examples with incidental camera motion and reframing. The reference sequences include (a) a push-in with pose changes and (b) downward reframing. The outputs retain the target subject and setting while realizing the demonstrated stylization or falling-petal effect. The layout and timestamps match Figure~\ref{fig:incidental_subject_motion}.}
    \label{fig:incidental_camera_motion}
\end{figure}

Figures~\ref{fig:incidental_subject_motion} and~\ref{fig:incidental_camera_motion} collect five selected examples of effect transfer with incidental reference motion.
The reference clips contain subject movement or camera reframing in addition to the intended visual effect.
Each example shows the target image, the reference sequence, and the output of our four-step model at the same five timestamps.

\paragraph{Subject motion.}
In Figure~\ref{fig:incidental_subject_motion}(a), the reference man enters from the left and continues walking as ribbons wrap around his body.
This walking trajectory is unrelated to the intended ribbon-wrapping effect.
Our output keeps the target woman at her original position while colorful ribbons appear and interlace around her upper body, preserving her appearance and indoor setting.
The target does not reproduce the reference man's entrance or lateral displacement, showing that, in this example, the model transfers the demonstrated effect without inheriting the incidental subject motion.
In (b), the reference dog walks across the frame during stone transformation; the target dog develops a stone-like surface while preserving its overall structure and the surrounding plaza.
In (c), the reference woman approaches the camera and becomes much larger in the frame during an outfit change.
The target man transitions into a suit, with the scooter and lakeside scene remaining coherent.
These examples show clear effect realization despite the substantial subject motion in the references.

\clearpage
\paragraph{Camera motion and reframing.}
In Figure~\ref{fig:incidental_camera_motion}(a), the reference view moves closer as the seated woman changes pose, with the mat and background structures visibly increasing in scale.
Our output realizes the doll-like facial appearance and jeweled headpiece on the target girl while retaining the table and surrounding scene.
In (b), the reference view shifts downward to reveal more of the ground and the woman's arms during falling petals.
The generated petals instead surround the target statue, whose seated form remains intact within the garden.
Together, these examples illustrate visually coherent effect transfer in the presence of camera and pose changes beyond the intended appearance transformation or particle effect.

\clearpage
\section{Effect Transfer from Real-Captured References}
\label{app:real_captured_references}

\begin{figure}[!ht]
    \centering
    \includegraphics[width=\linewidth]{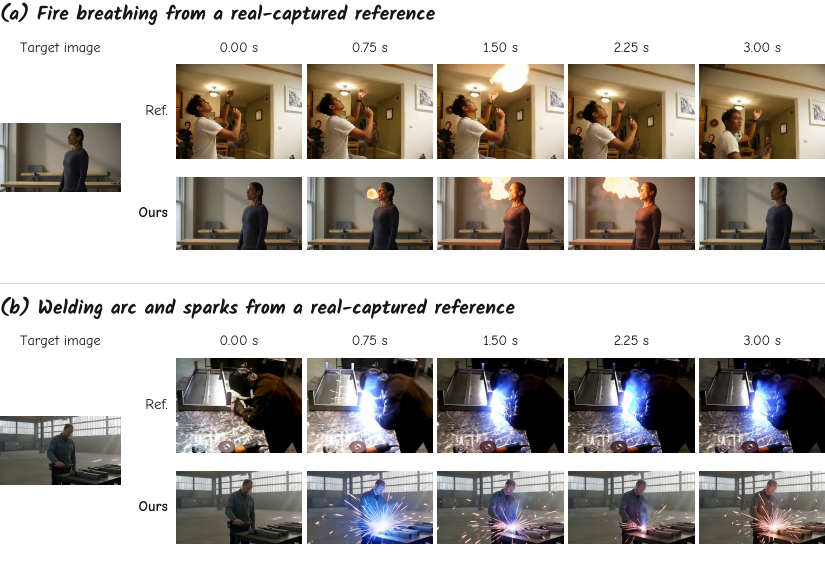}
    \caption{Effect transfer from real-captured references: (a) fire breathing and (b) a welding arc with sparks. The target image is shown on the left; each pair displays the real reference and our four-step output at 0, 0.75, 1.50, 2.25, and 3.00\,s. Original frame aspect ratios are preserved. These are selected qualitative examples from the 48 real-reference pairs.}
    \label{fig:real_captured_reference_transfer}
\end{figure}

Figure~\ref{fig:real_captured_reference_transfer} presents two selected examples from 48 curated pairs with real-captured reference videos from Kinetics-700-2020.\footnote{Dataset description: \url{https://arxiv.org/abs/2010.10864}.}
Each reference is trimmed to 49 frames at 16\,fps and paired with a first-frame image from our dataset.
We use our final four-step model without additional fine-tuning on these real references.

\paragraph{Fire breathing.}
In Figure~\ref{fig:real_captured_reference_transfer}(a), the reference records a man exhaling a brief flame indoors.
Our output produces an orange-yellow flame from the target woman's mouth; the flame expands and then disappears while her appearance, dark clothing, and workshop remain coherent.
The effect is attached to the target subject despite differences in the reference actor, viewpoint, and background.

\paragraph{Welding arc and sparks.}
In Figure~\ref{fig:real_captured_reference_transfer}(b), the reference records a worker welding a metal workpiece, with a bright blue-white arc and scattered sparks.
Our output transfers the concentrated glow and radiating sparks to the target worktable, with the effect localized near the tool and metal pieces.
The man's appearance, clothing, and surrounding workshop remain coherent as the glow flickers and the sparks spread across the scene.
These selected cases provide qualitative evidence that Reveris can transfer effects demonstrated in real recordings to different subjects and scenes.

\clearpage
\section{Failure Analysis}
\label{app:failure_analysis}
\subsection{Delayed Subject Appearance}
\label{app:delayed_subject_binding}

\begin{figure}[!ht]
    \centering
    \includegraphics[width=\linewidth]{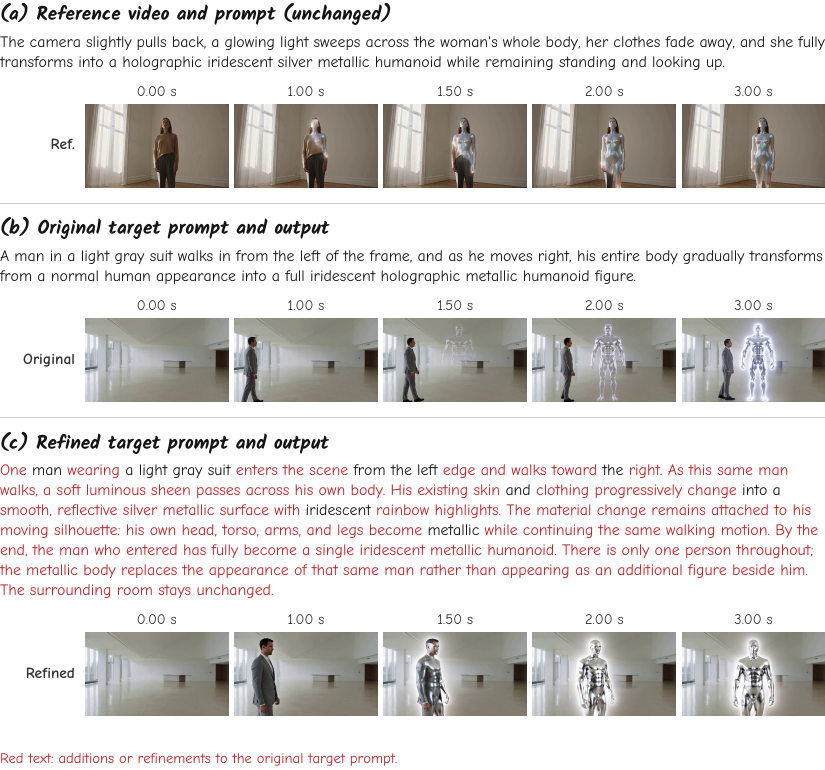}
    \caption{Failure and correction for a subject entering after the first frame. (a) The reference video and its unchanged prompt. (b) The original target prompt produces an additional metallic figure. (c) Explicitly binding the transformation to the entering man corrects this error in the illustrated example. The complete prompts are shown; additions and refinements to the target prompt are highlighted in red. The first output frame shows the empty input scene.}
    \label{fig:delayed_subject_binding}
\end{figure}

Figure~\ref{fig:delayed_subject_binding} illustrates a subject-binding failure when the target subject is absent from the first frame and enters the scene later.
The input image shows an empty room, while the target description specifies a man walking into the scene and gradually becoming metallic.
Without an initial visual observation of the target subject, Reveris may fail to bind the reference appearance change to the subsequently appearing person.
In this example, the original output introduces a separate metallic figure beside the man instead of transforming his own body.
We refine the target prompt to explicitly attach the material change to the same man's existing skin, clothing, and moving silhouette, while keeping the input media, reference prompt, and model unchanged.
The refined output shows the entering man himself progressively becoming metallic, correcting the subject-binding error in this example.

\clearpage
\subsection{Co-occurring Effects in the Reference}
\label{app:water_effect_selection}

\begin{figure}[!ht]
    \centering
    \includegraphics[width=\linewidth]{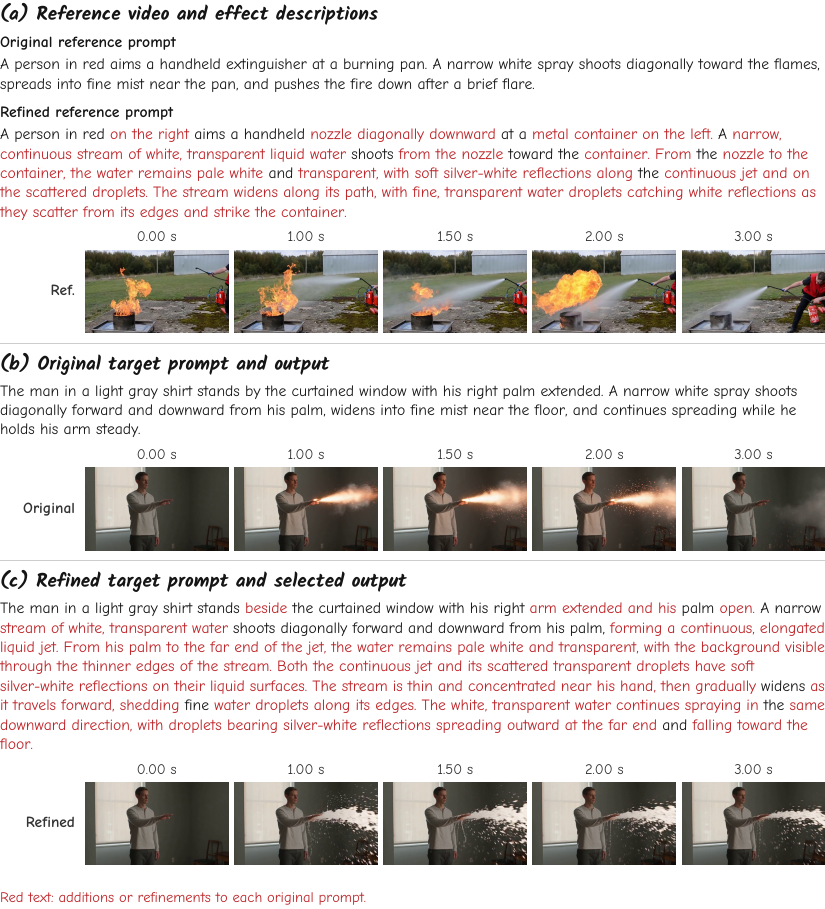}
    \caption{Effect selection when water and fire co-occur in a reference. (a) The unchanged reference video, with the original and refined reference prompts. (b) An original output mixing orange emission and sparks into the intended spray. (c) A selected output with refined prompts emphasizing the water's material and motion. Complete prompts are included; additions and refinements are highlighted in red.}
    \label{fig:water_effect_selection}
\end{figure}

Figure~\ref{fig:water_effect_selection} shows a real-captured reference where water spraying co-occurs with flames.
The original output mixes orange emission and sparks into the intended spray, suggesting that accompanying effects can interfere with selecting the desired material appearance.
We refine both prompts to specify the water jet's transparency, silver-white reflections, continuity, and scattered droplets.
With the input media and model unchanged, the selected refined output emphasizes a white jet and dispersed droplets, more closely matching the intended water-spraying effect.

\clearpage
\section{More Analysis of Visual Reference Conditioning}
\label{app:target_direction}

\begin{figure}[!ht]
    \centering
    \includegraphics[width=\linewidth]{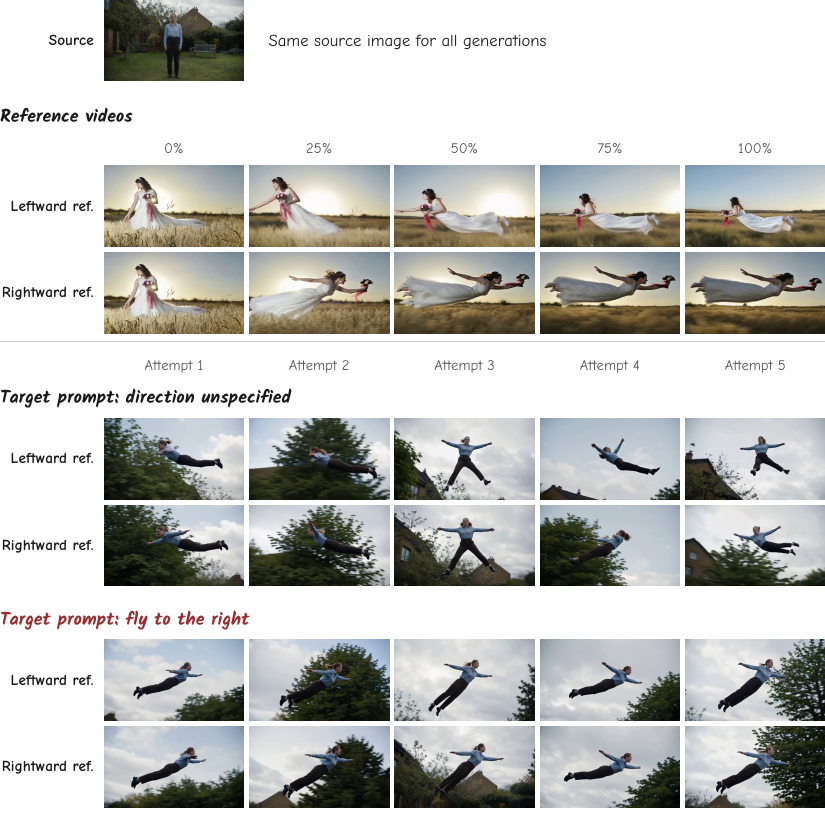}
    \caption{Additional qualitative results. The source image and reference videos are shown above five generation attempts for each target description. Leftward/rightward labels identify the reference input. Output snapshots are taken at the same point in each sequence.}
    \label{fig:target_direction}
\end{figure}

Figure~\ref{fig:target_direction} provides additional qualitative results on visual effect transfer, using flight as an example.
Both settings use the same source image and two opposite-flight reference videos, with a shared reference caption that does not specify direction.
We make five generation attempts with each reference under each setting.
When the target prompt also leaves direction unspecified, the outputs do not consistently follow the reference direction.
In this example, explicitly requesting rightward flight produces rightward motion in all five attempts with either reference.

\end{document}